\documentclass[11pt]{article}
\pdfoutput=1
\usepackage[margin=0.9in]{geometry}
\usepackage[utf8]{inputenc}
\usepackage[T1]{fontenc}
\usepackage{amsmath,amsfonts,amssymb,graphicx,booktabs,xcolor,hyperref,url,microtype}
\hypersetup{hidelinks}%
\usepackage[numbers,compress,super]{natbib}
\usepackage{caption}
\usepackage{setspace}
\usepackage{placeins}

\newcounter{SIfigN}\newcounter{SItabN}
\newcommand{\SIfig}{\setcounter{figure}{\value{SIfigN}}\stepcounter{SIfigN}\renewcommand{\figurename}{Supplementary Fig.}\renewcommand{\theHfigure}{SI.\arabic{figure}}}
\newcommand{\SItab}{\setcounter{table}{\value{SItabN}}\stepcounter{SItabN}\renewcommand{\tablename}{Supplementary Table}\renewcommand{\theHtable}{SIT.\arabic{table}}}

\newcommand{\idxitem}[3]{\noindent\hspace*{1.2em}\hyperref[#1]{\makebox[3.7cm][l]{#2~\ref*{#1}}#3}\dotfill\pageref{#1}\par}
\newcommand{\idxsec}[3]{\noindent\hspace*{1.2em}\hyperref[#1]{\makebox[3.7cm][l]{#2}\textit{#3}}\dotfill\pageref{#1}\par}
\newcommand{\idxsub}[3]{\noindent\hspace*{2.6em}\hyperref[#1]{\makebox[3.7cm][l]{#2~\ref*{#1}}#3}\dotfill\pageref{#1}\par}
\newcommand{\apppart}[3]{\clearpage\phantomsection\label{#1}\pdfbookmark[1]{#2}{bm:#1}\subsection*{#2}\noindent #3\par}

\renewcommand{\thefootnote}{\fnsymbol{footnote}}%
\title{Life in Higher Dimensions}
\usepackage{authblk}
\makeatletter
\renewcommand{\maketitle}{\vspace*{0pt plus 1fill}\begin{center}{\LARGE\bfseries \@title \par}\vskip 1.8em plus 1fill{\lineskip .3em\begin{tabular}[t]{c}\@author\end{tabular}\par}\end{center}\@thanks\vskip 1.6em plus 2fill}
\makeatother

\author[1]{Adidev Jhunjhunwala\thanks{Correspondence to: aj3337@columbia.edu}}
\author[1]{Jiong Lin}
\author[1]{Judah Goldfeder}
\author[1]{Hod Lipson}
\affil[1]{Creative Machines Lab, Columbia University, New York, NY}
\date{}

\begin{document}
\maketitle\renewcommand{\thefootnote}{\arabic{footnote}}

{\setstretch{2}\noindent\textbf{Every living thing we know, and every body evolved in a simulated physical world, has existed in three dimensions or fewer. Which number evolution itself favours has never been tested. Here we present a physics simulator in which the number of spatial dimensions is a parameter, and use it to co-evolve the bodies and brains of soft organisms in two to five dimensions. Each added dimension opens new ways to move, such as \textit{ralking}, a walk and a roll at the same time, but makes a working body harder to find. Organisms evolved in four dimensions are faster for their size than those evolved in three ($p = 0.02$). The Goldilocks zone of evolution is one spatial dimension above our own.}\par}
\vspace{14pt}

\begin{center}
\includegraphics[width=\textwidth]{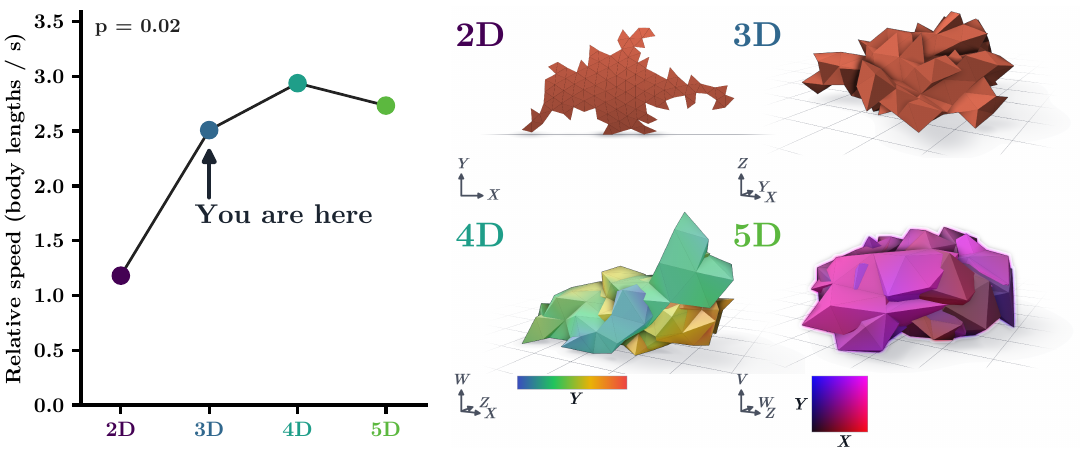}
\captionof{figure}{\textbf{Organisms evolved in each dimension.} Left: relative speed, in body lengths per second, of the best organism of each run; mean of the five runs; $p$, 4D against 3D, permutation test over the 16 main and rolling-penalised runs of the two dimensions (\hyperref[sec:si-stats]{S14}). Right: walkers mid-stride in two to five dimensions. In 4D, the body is drawn along $X$, $Z$ and $W$ (up), and colour shows its position along $Y$. In 5D, it is drawn along $Z$, $W$ and $V$ (up), and colour shows its position along $X$ (red) and $Y$ (blue).}
\label{fig:front}
\end{center}
\clearpage

What would life look like if it had evolved in higher spatial dimensions? How would we see and begin to understand it? What would that tell us about our own world, and what could we do with it? Nobody knows, because evolution and our efforts to mimic it have only ever happened in three. We show that each added dimension opens new ways to move but makes them harder for evolution to find, and that the balance between these two constraints is best in four dimensions.

\textbf{Walk 'n roll.} Anyone who has read \emph{Flatland}\cite{abbott1884flatland} knows how severely impractical life in two dimensions would be, starting with how you move. A flat body can only go around what is in its way: it cannot step over it or crawl under it, and its limbs cannot pass one another. A third dimension addresses this; limbs can swing side by side, and a body can step over or duck under what it meets. A fourth dimension adds even more: evolution can find bodies that walk and roll at once, turning over as they travel while their bodies keep stepping against the ground (\hyperref[sec:si-ralking]{S13}). We call it \emph{ralking}. Each added dimension gives a body new advantages, and that is before we consider anything beyond locomotion, such as the inherent complexity needed for meaningful life.

\textbf{The curse of dimensionality.} Fisher showed that the more traits an organism must get right at once, the less likely a random change is to help\cite{fisher1930genetical}. A change that improves one trait usually harms another. Orr later called this the cost of complexity\cite{orr2000adaptation}. Fisher and Orr were thinking about an organism's traits, such as the length of a leg or the strength of a muscle. We apply the same rule to independent spatial dimensions. A body in more dimensions has more parts and muscles to co-ordinate. The organism needs more points of support just for static balance, two in a plane, three in our world and four in the next, so there are more feet to coordinate and more sideways directions to slip in. Finding a body and a gait that work becomes far harder. Somewhere in these sets of dimensions lies a Goldilocks zone: enough dimensions that life can be complex and meaningful, but not so many that evolution can no longer find what the extra room offers. The question is where.

\textbf{We are Flatlanders.} Nobody has been able to test this. Higher-dimensional physics simulators have so far handled only rigid bodies\cite{tenbosch2020ndimensional} and passive elastic solids\cite{shi2025hyperdimensional}, never an organism that moves itself. The principles of evolution have shaped more than the animals around us. Computer scientists have used them to build search algorithms\cite{holland1975adaptation}. Engineers have adapted them to design soft robots in two and three dimensions\cite{hiller2012automatic,kriegman2020scalable}. The field of artificial life exists to study life as it could be\cite{langton1989artificial} using evolution as the key mechanism. Chemists have built a DNA with eight letters instead of four that stores information and can be read out into RNA\cite{hoshika2019hachimoji}, which shows that the code of life did not have to be the one we have. We have varied almost everything, from what bodies are made of\cite{cheney2013unshackling,kriegman2020scalable} to how bodies and brains evolve together\cite{sims1994evolving,lipson2000automatic,strgar2024evolution} and where creatures live\cite{corucci2018evolving}. But all of our attempts at mimicking evolution have happened in worlds we can see: in three dimensions, inherited from the world we happen to live in, or in two, which are easy to see and troubleshoot. 

\textbf{Why three?} The laws of physics suggest that three dimensions are special, the only number in which planets keep stable orbits and atoms hold together\cite{ehrenfest1917way,tegmark1997dimensionality}. The anthropic principle reminds us that we could only ever observe a universe that allows observers\cite{carter1974large}; that is, life exists here because it can. Mathematics singles out a different number: four-dimensional space behaves unlike every other dimension, with shapes that exist nowhere else\cite{freedman1982topology,donaldson1983application}. Going to higher dimensions is already a trick for solving problems in three: chemists let atoms move through a fourth dimension to get around barriers that trap them in three, then press the structure flat again\cite{vanschaik1993structure,pickard2019hyperspatial}, and so discover stable structures of crystals and molecules. A body might be designed the same way. But whether evolution itself prefers three dimensions, or would do better in more, has never been tested.

\textbf{Just right.} We test it in a simulator in which the number of dimensions is a free parameter: a body is a matrix with one row per point, and each dimension adds one column. Bodies and gaits are evolved with the same algorithm in any dimension. They are compared by dimensionally agnostic metrics such as relative speed and the Froude number, which biologists use to compare animals of different sizes\cite{alexander1984gaits}. We test this on locomotion because the way an animal moves shapes much of its morphology\cite{webb1984body,irschick2001integrating}. The muscles that drive swimming make up more than half the body of an open-water fish\cite{johnston2011growth}. A bird is built around flight\cite{biewener2011muscle} and a horse around running\cite{hildebrand1960run}, so how well evolution can make a body move tells us a great deal about what it can build. Random bodies learn to move less often with every added dimension, as Fisher predicts\cite{fisher1930genetical,orr2000adaptation}; yet as organisms evolve, four dimensions produce the fastest organisms for their size ($p = 0.02$ against three dimensions).

\subsection*{How do you build a life-form in any dimension?}
\begin{figure}[!htbp]
\centering
\includegraphics[width=\textwidth]{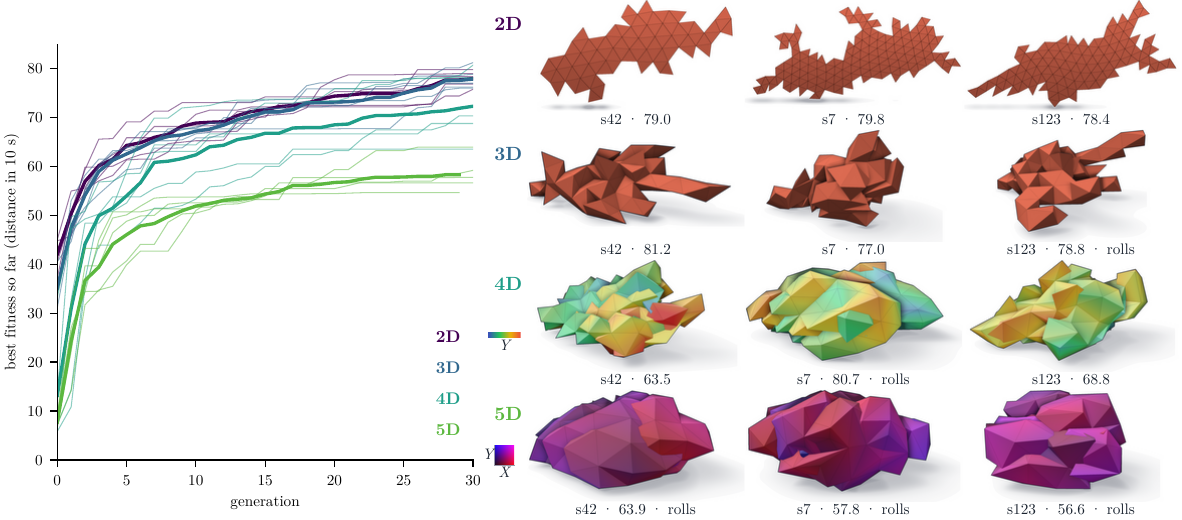}
\caption{\textbf{Walking evolves in every dimension.} Left, best fitness (distance walked in 10\,s) against generation; thin lines are the five seeds, bold lines their mean. Right, champions of three independent runs in each dimension, mid-stride; 4D and 5D bodies are drawn along three axes, with colour for the rest (keys).}
\label{fig:loop}
\end{figure}

Organisms in every dimension start the same way: with a random body and a fresh brain. The brain is a neural network that sets the target length of every muscle over time. At first its commands are random and the body wiggles in place. The brain is then trained by gradient descent through a differentiable simulator\cite{hu2020difftaichi,strgar2024evolution}, and the training rewards the distance the body travels in ten seconds. Evolution chooses the bodies\cite{sims1994evolving}. In each generation the fastest organisms are given the most offspring, and a child is its parent with one change to its body: cells are added, removed, or both, so that a limb grows, a part is cut away or the surface is reshaped. Each child inherits its parent's brain and trains it again on its modified body. New random bodies are added every generation. Selection trades speed against age. The older a lineage is, the faster it must be to stay; a young lineage can survive while still slow. This is age--fitness Pareto optimization\cite{schmidt2010age}, and it keeps new morphologies from being crowded out by old ones. The same loop runs, unchanged, in any dimension (Methods; Fig.~\ref{fig:loop}).

Every body is built from one kind of cell, the simplest solid in any dimension, the one with the fewest corners that still enclose space: a triangle in two dimensions, a tetrahedron in three, and in four and five their higher-dimensional relatives, each made by adding one corner to the cell below it (Fig.~\ref{fig:methods-dim}a). Cells sit on a lattice, with filler cells above two dimensions\cite{conway1999sphere}, and every edge of every cell is a muscle, so the same body plan carries exponentially more muscles as the dimension rises. Bodies are kept as one solid with no internal cavity or tunnel, in any dimension. For the comparison to be fair, the physics must behave consistently in every dimension. The only parameters that change with dimension are stiffness and mass, which follow a fixed rule that keeps bodies comparable across dimensions (Methods). We validate the physics with drop and energy-conservation tests (Supplementary Fig.~\ref{fig:ed-physics}). 

\subsection*{How do we visualize life in higher dimensions?}
\begin{figure}[b!]
\centering
\includegraphics[width=\textwidth]{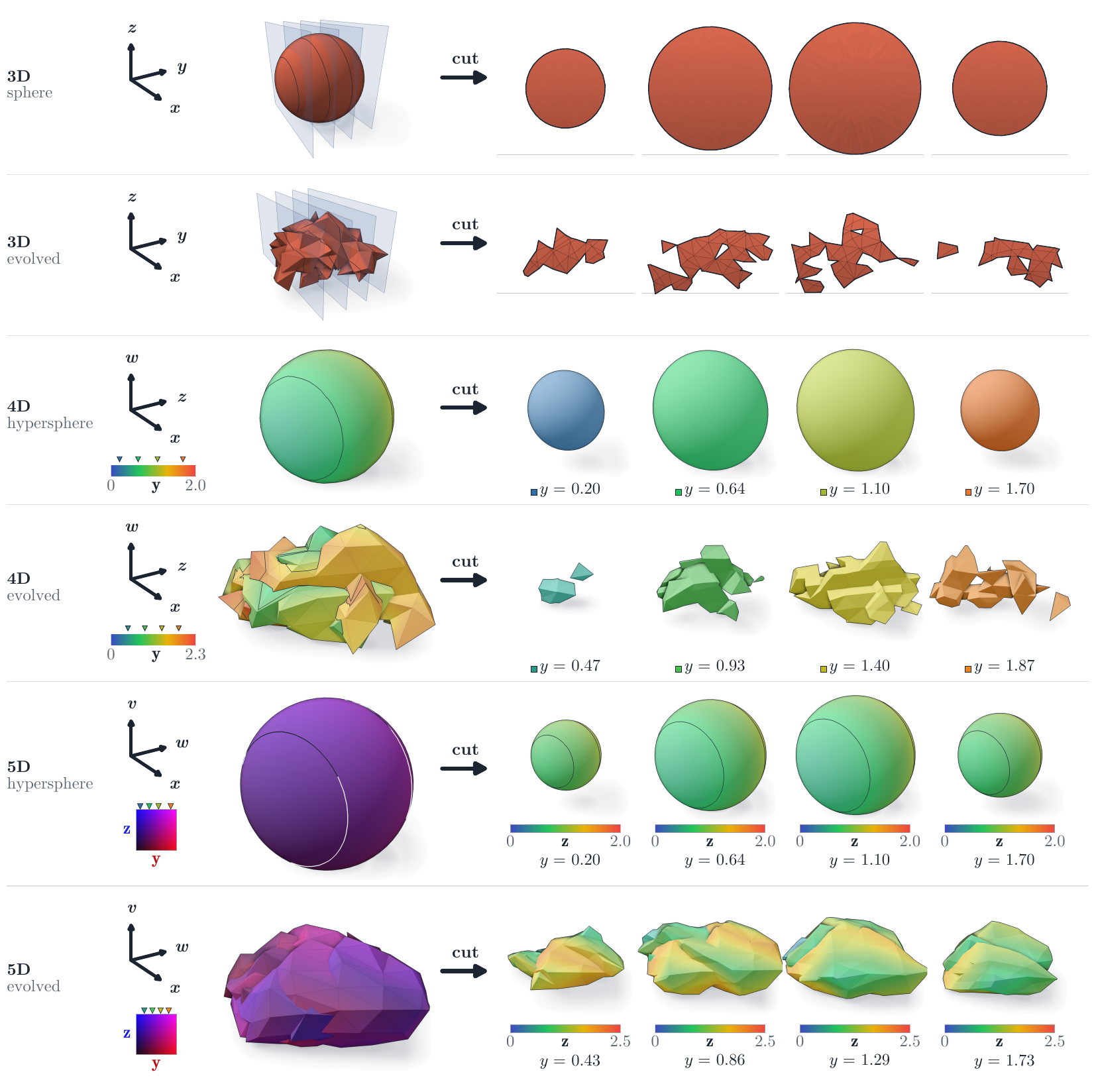}
\caption{\textbf{Seeing higher dimensions by slicing.} Each row cuts a body at four values of one axis. A sphere leaves circles, a four-dimensional hypersphere leaves spheres, a five-dimensional hypersphere leaves four-dimensional hyperspheres. In the 5D rows the uncut body uses red for $y$ and blue for $z$; a cut along $y$ leaves $z$ only, shown in the colours of the 4D rows, with its own colour bar.}
\label{fig:see4d}
\end{figure}

We cannot see more than three dimensions at once, so a higher-dimensional body has to be shown in pieces. In \emph{Flatland}, a Sphere passing through the plane appears to the flat narrator as a circle that grows and shrinks\cite{abbott1884flatland}. We do the same: a four-dimensional organism cut along one of its sideways axes leaves a stack of ordinary three-dimensional solids, much as a 3D printer builds an object from layers, and a five-dimensional organism leaves four-dimensional ones (Fig.~\ref{fig:see4d}). The other way to see a body is to leave one axis out of the drawing and show it as colour. If the vertical axis is kept, gravity stays in view and the physics can be checked by eye: a body falls, lands and pushes against the ground as it should. If the vertical axis is the one left out, a rolling body seems to phase through itself, because its parts cross the slice we are looking at (\hyperref[sec:si-ralking]{S13}). Interactive viewers of all of these are at \url{https://ajhun.com/n-dimensional-evolved-robots.html}.

\subsection*{Which dimensionality is best for evolution?}

Locomotion evolves in every dimension (Fig.~\ref{fig:loop}), but distance and fitness do not compare dimensions fairly, because bodies differ in size, shape and the dimensionality they occupy. We account for this with two metrics. The first is relative speed, in body lengths per second. The second is the Froude number, $\mathrm{Fr} = v^2/(gL)$, the ratio of inertial to gravitational forces on a body. William Froude devised it to scale ship models to full-size hulls, and biomechanists\cite{alexander1984gaits} later adopted it to compare animals of very different sizes: a dog and a lion moving at the same Froude number move in dynamically similar ways. The same principle lets us compare organisms whose number of dimensions differs.

\begin{figure}[b!]
\centering
\includegraphics[width=\textwidth]{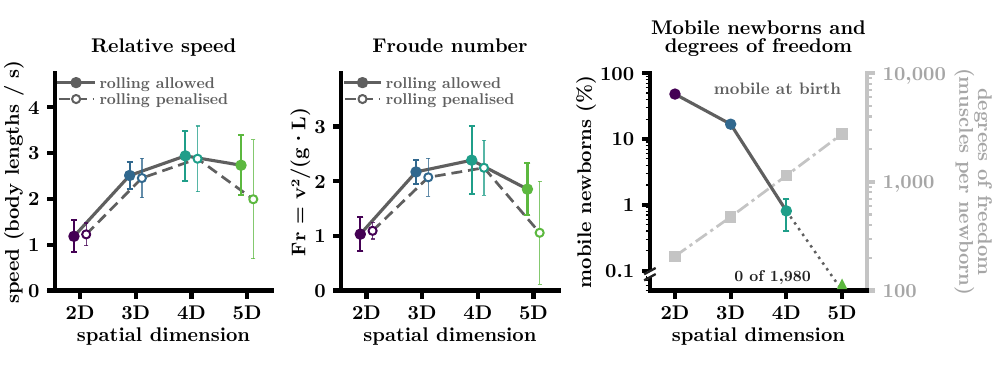}
\caption{\textbf{Three and four dimensions produce the fastest organisms for their size.} Left and middle, speed of each run's champion, in body lengths per second and as a Froude number. Solid, rolling allowed; dashed, rolling penalised. Right, share of newborns that are mobile (circles; none of 1,980 in 5D) and their average degrees of freedom (grey squares, log scale). Bars, 95\% confidence intervals.}
\label{fig:goldilocks}
\end{figure}

Measured this way, organisms in three and four dimensions are the most efficient movers (Fig.~\ref{fig:goldilocks}). Their champions cover about twice as many body lengths per second as two-dimensional ones, and their Froude numbers are about twice as high. Two-dimensional organisms come last, as the rest of our findings predict: their bodies are more than twice as long as three-dimensional ones, so the same distance travelled is less than half the speed for their size. Four dimensions is ahead of three in relative speed by 0.43 body lengths per second. The gap is the same in the rolling-penalised runs described below, and over all 16 runs of the two dimensions it is significant ($p = 0.02$, permutation test; \hyperref[sec:si-stats]{S14}, Supplementary Table~\ref{tab:si-stats-pooled}). Froude numbers follow the same order, by a smaller margin. Compute rises exponentially with the number of nodes, so we launched only five runs per dimension, a number we judged to be enough for a moderately significant result. Further runs would give higher confidence. The five-dimensional runs alone took about 2,300 GPU-hours on Nvidia H200 GPUs (\hyperref[sec:si-compute]{S15}).

Part of this comes from a movement that the fourth dimension opens. Two of the five four-dimensional champions \emph{ralk}: they turn over again and again while their bodies keep stepping against the ground, and so do all five five-dimensional champions (\hyperref[sec:si-ralking]{S13}, Supplementary Fig.~\ref{fig:si-ralking}). Rolling keeps a body on the ground and adds to each stride (\hyperref[sec:si-ralking]{S13}), but it may not be practical in varied and uneven environments, so we ran three more trials in each dimension with a penalty on net rotation (Methods; dashed lines in Fig.~\ref{fig:goldilocks}). Two, three and four dimensions barely change. Five dimensions, whose champions all rolled, falls to the level of two. Five dimensions is fast only by rolling, although its walkers still cover more body lengths per second than two-dimensional ones; three and four dimensions come out on top either way.

The other side of the balance is a cost that rises with every dimension (Fig.~\ref{fig:goldilocks}, right). We call a body mobile when it reaches a Froude number of 0.16 (Methods). Nearly half of random two-dimensional bodies are mobile once trained; the share falls steeply with each added dimension, and none of 1,980 random five-dimensional bodies is mobile. Evolution recovers part of this, but within eight generations of their founders only a few per cent of four- and five-dimensional lineages contain a mobile body (Supplementary Fig.~\ref{fig:ed9}). This is consistent with the cost of complexity\cite{fisher1930genetical,orr2000adaptation}, although it is measured within a fixed learning budget (Methods): a random body in more dimensions has more coordinates and many more muscles that must work together before it can move.

The ranking is set by the balance between these two trends. A flat body is easy to make walk but has little it can do: it cannot move sideways, turn, or place one limb beside another. A five-dimensional body has the most room, but almost no random body finds a way to use it. Three and four dimensions have enough room to evolve fast gaits and few enough coordinates that evolution can still find them. Beyond five dimensions the trend points further down: our simulator also runs in six, but because the cost of simulation grows steeply with each dimension (\hyperref[sec:si-compute]{S15}), we limit our analysis to five.

To compare dimensions we had to decide which parameters change from one dimension to the next and which stay the same. We based each decision on what makes physical sense for a cell, for example how its mass and stiffness should change when it gains a dimension. We did not tune any setting towards a ranking we wanted. We kept the physics consistent across dimensions and let evolution answer the question. Compute cost limited us to five runs per dimension, and more runs would give higher confidence. We studied a single setting, soft bodies made of simple cells that we evolved with only locomotion in mind. We chose locomotion because, as we argue in the introduction, it is central to the evolution of the morphology of organisms.

Evolution in our world never had a choice of dimension: we observe three because that is where we are\cite{carter1974large}. When we give it one, four dimensions produce organisms that are faster for their size than those of three ($p = 0.02$). A fourth dimension gives a body more ways to move than our world allows, and the cost of finding a good solution has not yet become too high: 16 of 1,980 random four-dimensional bodies are mobile, against none in five. Life as we know it is the best that evolution has done in three dimensions, not the best that evolution can do.

\clearpage

\section*{Methods}

\subsection*{Evolution}

\begin{figure}[p]
\centering
\includegraphics[width=\textwidth]{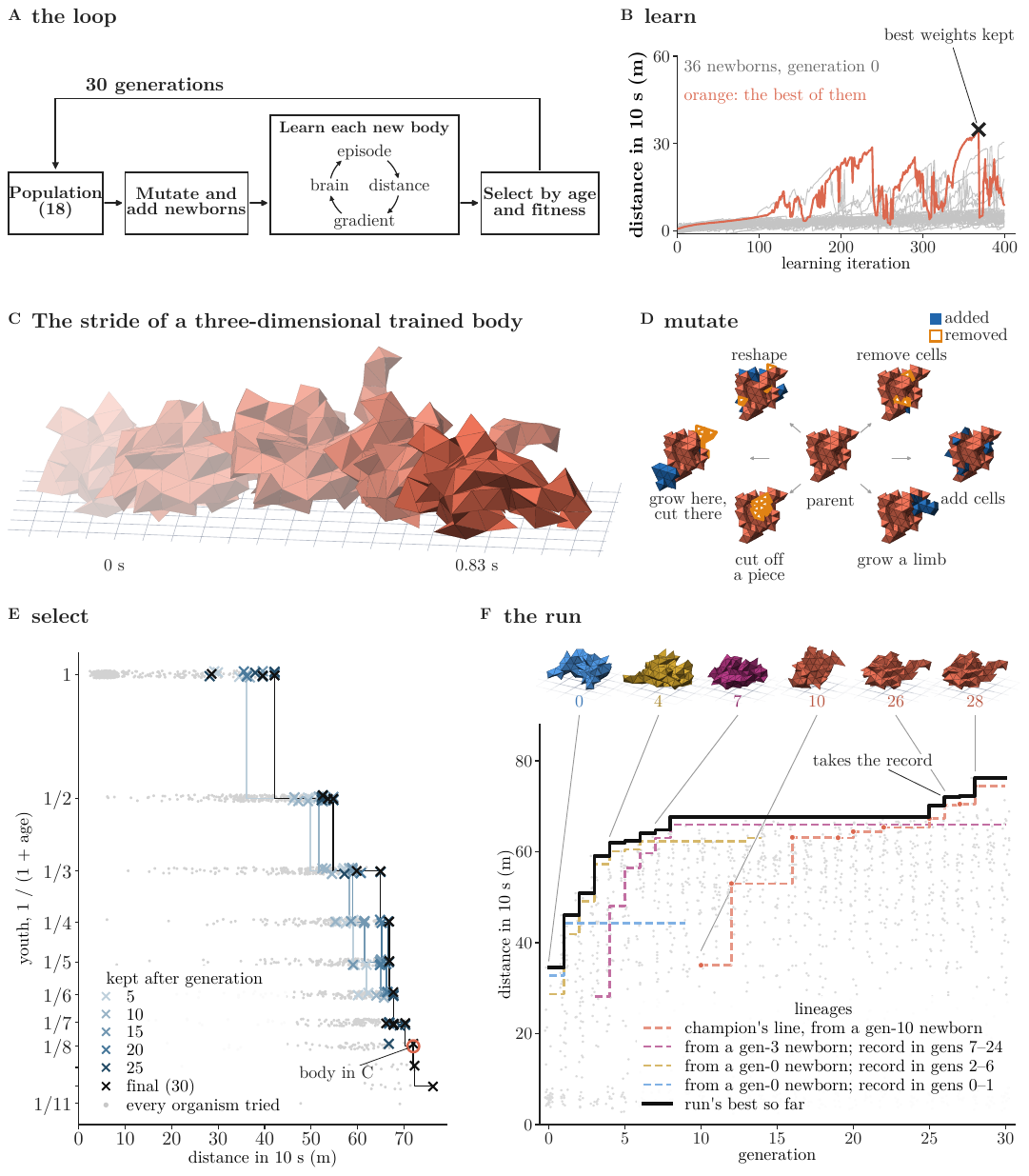}
\caption{\textbf{How an organism learns and evolves (3D).} \textbf{A}, The outer loop; the inner loop trains each new body's brain for 400 iterations. \textbf{B}, Generation-0 newborns learning from scratch; orange, the best. \textbf{C}, One stride of an organism of generation 26 on the champion's line. \textbf{D}, Six kinds of mutation (blue, cells added; outlined, cells removed). \textbf{E}, Every organism tried (grey) and those kept after generations 5--25 (light to dark) and 30 (black). \textbf{F}, One run: black, best so far; dashed, four lineages (orange, the champion's), offset; grey, every organism.}
\label{fig:methods-evo}
\end{figure}

\paragraph{A newborn.} Every lineage starts from a newborn: a random body with an untrained brain (Fig.~\ref{fig:methods-evo}B). The body is a set of cells whose edges are muscles. The brain is a freshly initialized neural network with three hidden layers of 512 units\cite{sitzmann2020implicit}. Every organism in every dimension has the same brain size. It is large enough that the brain does not limit the body in any dimension (see Higher dimensions). The brain reads a clock and the position and velocity of every node of the body, and 120 times a second it sets the target length of every muscle, by up to 40\% either way (\hyperref[sec:si-brain]{S4}).

\paragraph{Inner loop: learning.} The inner loop teaches a body to walk. The body does not change; only its brain learns. For each new body the brain's weights are trained by gradient descent for 400 iterations (Fig.~\ref{fig:methods-evo}B). Each iteration simulates one 10-s episode and passes the gradient of the distance travelled back through every step of the simulation\cite{werbos1990backpropagation,degrave2019differentiable,strgar2024evolution}. Penalties on jerky motion\cite{flash1985coordination} stop the brain from learning to vibrate; they are not part of fitness. Learning curves are erratic\cite{metz2021gradients,suh2022differentiable}, given the many degrees of freedom, particularly in higher dimensions, so we keep the best of the 400 versions of the brain and score it in one more episode, which gives the organism's fitness (\hyperref[sec:si-learning]{S5}).

\paragraph{Outer loop: evolution.} The outer loop evolves the body: over 30 generations it mutates bodies, trains every new one, and keeps those that move farthest in 10\,s (Fig.~\ref{fig:methods-evo}A). A child is its parent with cells added, removed, or both (Fig.~\ref{fig:methods-evo}D), and it inherits its parent's brain and trains it again\cite{whitley1994lamarckian,jelisavcic2019lamarckian} (Supplementary Fig.~\ref{fig:ed8}). Old lineages have therefore had many rounds of learning, and on distance alone a new body would rarely survive. So we use age--fitness Pareto selection\cite{schmidt2010age,schmidt2011agefitness,hornby2006alps}, which sets each organism against only those of its own age or younger. Age counts mutations since the lineage's newborn, not generations as in the original algorithm. The fastest creatures always survive and are chosen as parents most often (Fig.~\ref{fig:methods-evo}E). New random bodies enter every generation, and a newborn competes only with other present and past newborns (\hyperref[sec:si-evolution]{S6}).

\subsection*{Higher dimensions}

\begin{figure}[!t]
\centering
\includegraphics[width=\textwidth]{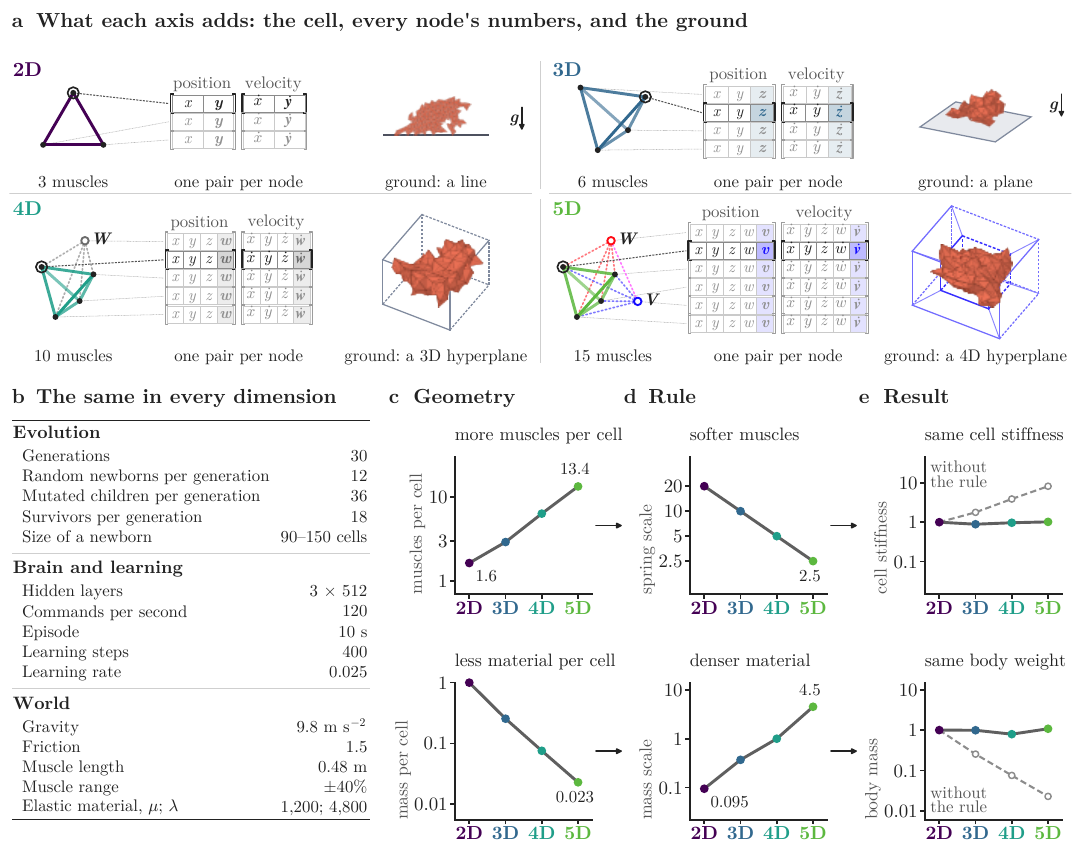}
\caption{\textbf{A body in any number of dimensions.} \textbf{a}, The cell of each dimension (solid, the 3D part; dotted, edges to the corners in the higher dimensions), every node's position and velocity (bold and shaded, the axis each dimension adds, which is the axis gravity acts along: $y$, $z$, $w$, $v$), and the ground: a line, a plane, a 3D hyperplane or a 4D hyperplane. \textbf{b}, Settings shared by all runs. \textbf{c}--\textbf{e}, For a body of 120 cells: more muscles per cell, and less mass per cell (at equal density), because each cell holds less material in a higher dimension (\textbf{c}); the two rules (\textbf{d}); and what they hold level (\textbf{e}), relative to 2D.}
\label{fig:methods-dim}
\end{figure}

\paragraph{One cell in every dimension.} Every body is built from one kind of cell, the simplest shape in its set of dimensions: a triangle in 2D, a tetrahedron in 3D, and in 4D and 5D their relatives with one more corner each (Fig.~\ref{fig:methods-dim}a). Every edge of a cell is a muscle, and all muscles have the same rest length. Cells sit on a lattice, with filler cells in higher dimensions in order to ensure a full packing\cite{conway1999sphere}, and a body's genome is the list of cells it occupies\cite{hiller2012automatic,cheney2013unshackling} (Supplementary Fig.~\ref{fig:ed6}, \hyperref[sec:S1]{S7}). We ensure that a body is one solid piece with no cavity or tunnel\cite{edelsbrunner2010computational}, because learning exploits bodies that fold through themselves (Supplementary Fig.~\ref{fig:ed7}, \hyperref[sec:S2]{S8}). Newborns in every dimension are drawn from the same range of sizes (\hyperref[sec:S3]{S8}).

\paragraph{Space and the ground.} A body's state is a table with one row per node and one column per axis, for position and for velocity. Adding a dimension adds a column, and the equations that move the body are written for any number of columns. Gravity acts along the last axis, and the ground is everything below a fixed height on that axis: a line under a 2D body, a plane under a 3D body, a three-dimensional hyperplane under a 4D body and a four-dimensional one under a 5D body (Fig.~\ref{fig:methods-dim}a).

\paragraph{What changes with dimension, and what does not.} The comparison rests on one rule: a setting is the same in every dimension unless geometry forces it to change, or unless holding it constant would make the comparison unfair (Fig.~\ref{fig:methods-dim}b--e). This results in two changes (\hyperref[sec:S6]{S9}). First, a cell has more edges in a higher dimension, so a body with the same number of cells has many more muscles. The stiffness of a spring network depends on how many springs meet at each node\cite{vangelder1998approximate}, so without a correction such a body would be far stiffer. The spring scale therefore halves the stiffness of a muscle with each added dimension, which keeps a cell about equally stiff. Second, each cell holds less material in a higher dimension, so a body with the same number of cells would be far lighter. The mass scale therefore raises the density of the material with dimension, so that such a body weighs about the same. Without these two changes, differences in fitness between dimensions would reflect the design of the cells, not the space. Everything else is the same in all 20 runs: the world an organism lives in, the learning and the evolution (Supplementary Table~\ref{tab:constant}).

The brain is held to the same size across dimensions, because any rule for growing it would be one more variable changed by choice. We validate that it is large enough to produce meaningful motion in any dimension. Even in five dimensions, where champions converge on \emph{ralking}, all three champions walked without \emph{ralking} once rolling was penalised (three seeds per dimension, otherwise identical). The brain did not limit them: \emph{ralking} is the more efficient way to move there (\hyperref[sec:si-measures]{S13}).

\paragraph{Measures.} A run's champion is the organism with the highest fitness over all generations. Its speed $v$ is the mean horizontal speed of the centre of mass between 4 and 10\,s of the 10-s episode, and $L$ its length along the direction of travel at 5\,s. The simpler measure is relative speed, $v/L$, in body lengths per second. The other is the Froude number, $\mathrm{Fr}_L = v^2/(gL)$\cite{alexander1984gaits}. The Froude number was first applied to locomotion with leg length as the length. Our organisms have no clearly defined limbs, so we use body length along the direction of travel, which is the fairest measure of size that every dimension shares. Both measures scale speed by body size, so they can be compared between dimensions. A body is mobile if $\mathrm{Fr}_L \ge 0.16$; mobility against degrees of freedom is shown in Supplementary Fig.~\ref{fig:si-mobile-dof}. A lineage, a newborn and all of its descendants, is mobile within $k$ generations if the newborn or any descendant born within $k$ generations of it is mobile (Supplementary Fig.~\ref{fig:ed-mobile}). Each dimension has five runs, and three more with rolling penalised; the tests between dimensions and the computing details are in \hyperref[sec:si-stats]{S14} and \hyperref[sec:si-compute]{S15}.

\paragraph{\emph{Ralking}.} Some champions turn over continuously as they travel, in the plane that contains the direction of travel and gravity. These bodies differ from a simple rolling cylinder because they continue to change shape against the ground while they turn, and this change of shape contributes more to their forward speed than the rotation does (\hyperref[sec:si-ralking]{S13}). We therefore call a champion a \emph{ralker} when its body completes more than one full turn during the 10-s episode and more than half of its forward speed comes from its change of shape. Seven champions meet this definition, two in 4D and all five in 5D: in each of them about nine tenths of the body's mass goes round its centre more than once in the plane of gravity and the direction of travel. In the remaining 13 champions (all in 2D and 3D, and three in 4D) at most an eighth does (Supplementary Fig.~\ref{fig:ed-rolling}). We found this gait only in four and five dimensions, and no champion in two or three dimensions turns over. Rolling alone has evolved in three dimensions\cite{sims1994evolving3d,kriegman2018how}, but the fourth dimension opens up this combined mode of locomotion, and it pays more with each dimension added: turning over keeps a body on the ground, four-dimensional \emph{ralkers} travel about a sixth farther than four-dimensional walkers, and five-dimensional champions lose about a quarter of their distance when turning is penalised.

\subsection*{Implementation}

\paragraph{The simulator.} The number of dimensions $d$ is an input to the simulator. Positions and velocities are stored as arrays with one column per axis (Fig.~\ref{fig:methods-dim}A), and the equations for the material, the muscles and contact are written for any number of columns, so the same code runs in two to five dimensions. Each node is a point mass, and each muscle is a damped spring whose length the brain sets. The solid between the nodes is an elastic material\cite{smith2018stable,sifakis2012fem}. Contact is handled in two ways. The ground pushes back on any node that sinks into it\cite{moore1988collision}, and friction holds a node on the ground still up to 1.5 times the normal force\cite{karnopp1985computer,stewart1996implicit}. Where a body touches itself, a barrier force pushes its surfaces apart\cite{li2020incremental}, which reduces self-overlap but does not prevent all of it. An episode lasts 10\,s: nodes are advanced at 1,440\,Hz, and the brain sets the muscles at 120\,Hz. The simulator is differentiable: at the end of an episode it returns the distance travelled and the gradient of that distance with respect to every weight of the brain. It is written in Taichi\cite{hu2019taichi} and uses Taichi's automatic differentiation, DiffTaichi\cite{hu2020difftaichi}; PyTorch\cite{paszke2019pytorch} holds the mesh arrays and stores the trained weights. The design follows differentiable simulators of soft robots in two and three dimensions\cite{hu2019chainqueen,du2021diffpd} and the voxel simulators used to evolve soft robots\cite{hiller2014dynamic,kriegman2020scalable}. Previous simulators of more than three dimensions handled only rigid bodies\cite{tenbosch2020ndimensional} and passive elastic solids\cite{shi2025hyperdimensional}. As a check, we drop a block of cells in every dimension and let it settle (Supplementary Fig.~\ref{fig:ed-physics}), and replaying each of the 20 champions on a CPU reproduced its fitness to within 2\% (\hyperref[sec:si-physics]{S2} and \hyperref[sec:si-stepping]{S12}). The 20 main runs trained about 30,000 organisms; a single run took 8 to 12 days on two GPUs in five dimensions, against under two days on one GPU in two dimensions (\hyperref[sec:si-compute]{S15}).

\section*{Data and code availability}
The simulator, the training code and the scripts that compute every number in this paper are at \url{https://github.com/adidevj7/life-in-higher-dimensions}. The repository also holds the data for every champion and interactive viewers of the higher-dimensional champions, which can be seen at \url{https://ajhun.com/life-in-higher-dims.html}.

\section*{Author contributions}
A.J. conceived the project, building on H.L.'s earlier work and advice. A.J. designed the simulator, implemented the methods, devised the analyses and ran the experiments. J.L. advised on the simulator and methods, and H.L. on the visualisations. J.L., J.G. and H.L. advised on the training and analysis pipelines. A.J. drafted the manuscript, and all authors revised and edited it.

\section*{Acknowledgements}
This work was supported by the NSF AI Institute in Dynamic Systems (Grant \#2624398). Computing was provided by the Empire AI Consortium, Inc, with support from Empire State Development of the State of New York, the Simons Foundation, and the Secunda Family Foundation. Generative AI has been used in the preparation of portions of this document, both in manuscript editing as well as in code writing, design, and data analysis.

\clearpage
\phantomsection\label{app:top}\pdfbookmark[0]{Supplementary Online Materials}{bm:app}
\section*{Supplementary Online Materials}
\renewcommand{\topfraction}{0.9}\clubpenalty=10000\csname @clubpenalty\endcsname=10000\widowpenalty=10000%
\noindent Each section holds the figures and tables its text discusses. Every line below is a link.

{\footnotesize\setlength{\baselineskip}{9pt}\setlength{\parskip}{0pt}
\renewcommand{\idxitem}[3]{\noindent\hspace*{1.2em}\hyperref[#1]{\makebox[4.3cm][l]{#2~\ref*{#1}}#3}\dotfill\pageref{#1}\par}%
\renewcommand{\idxsub}[3]{\noindent\hspace*{2.6em}\hyperref[#1]{\makebox[4.3cm][l]{#2~\ref*{#1}}#3}\dotfill\pageref{#1}\par}
\renewcommand{\idxsec}[3]{\noindent\hspace*{1.2em}\hyperref[#1]{\makebox[4.3cm][l]{#2}\textit{#3}}\dotfill\pageref{#1}\par}
\idxsec{sec:si-champions}{S1}{Every champion}
\idxsub{fig:ed-champions}{Supplementary Fig.}{Every champion}
\idxsec{sec:si-physics}{S2}{Checking the physics}
\idxsub{fig:si-validation}{Supplementary Fig.}{Physics check in every dimension}
\idxsec{sec:si-seeing}{S3}{Seeing higher-dimensional bodies}
\idxsub{fig:si-fivesides}{Supplementary Fig.}{From four and five sides}
\idxsub{fig:ed-dropping}{Supplementary Fig.}{Dropping dimensions}
\idxsub{fig:si-sections}{Supplementary Fig.}{Cross-sections}
\idxsec{sec:si-brain}{S4}{The brain}
\idxsub{fig:si-brain}{Supplementary Fig.}{The brain}
\idxsec{sec:si-learning}{S5}{Learning and inheritance}
\idxsub{fig:si-inheritance}{Supplementary Fig.}{Learning with and without inheritance}
\idxsec{sec:si-evolution}{S6}{Evolution and mutation}
\idxsub{tab:si-operators}{Supplementary Table}{The six mutation operators}
\idxsub{fig:si-mutations}{Supplementary Fig.}{The six mutation operators}
\idxsec{sec:si-cells}{S7}{Cells}
\idxsub{tab:si1}{Supplementary Table}{The cell types}
\idxsec{sec:si-solid}{S8}{Solid bodies and body size}
\idxsub{fig:ed-bodies}{Supplementary Fig.}{Bodies, defects and repairs}
\idxsub{fig:si-bodies}{Supplementary Fig.}{Bodies in the reported runs}
\idxsec{sec:si-dims}{S9}{What changes with dimension}
\idxsub{tab:si-phys-dims}{Supplementary Table}{What differs between dimensions}
\idxsub{tab:ed-settings}{Supplementary Table}{Settings shared by all dimensions}
\idxsec{sec:si-material}{S10}{Material and muscles}
\idxsec{sec:si-contact}{S11}{Contact}
\idxsec{sec:si-stepping}{S12}{Time stepping and remaining checks}
\idxsec{sec:si-measures}{S13}{Measures, rolling and ralking}
\idxsub{fig:si-measures}{Supplementary Fig.}{Length, speed and Froude number}
\idxsub{fig:ed-mobile}{Supplementary Fig.}{Mobile newborns and lineages}
\idxsub{fig:si-mobile-dof}{Supplementary Fig.}{Mobility against degrees of freedom}
\idxsub{tab:ed-champions}{Supplementary Table}{Every run's champion}
\idxsub{fig:ed-rolling}{Supplementary Fig.}{Rolling and \emph{ralking}}
\idxsec{sec:si-stats}{S14}{Statistics}
\idxsub{tab:si-stats}{Supplementary Table}{Tests between dimensions, main runs}
\idxsub{tab:si-stats-pooled}{Supplementary Table}{Tests between dimensions, main and rolling-penalised runs}
\idxsec{sec:si-compute}{S15}{Compute}
\idxsub{tab:si-hardware}{Supplementary Table}{Compute}
}

\apppart{part:SI}{Supplementary Information}{S1 shows every champion. S2 and S3 check the physics and show how higher-dimensional bodies are drawn. S4--S6 follow the Methods on evolution, S7--S9 on higher dimensions and S10--S12 on the implementation; S13--S15 give the measures, statistics and compute.}

\FloatBarrier
\subsubsection*{S1. Every champion}
\begin{figure}[!h]\SIfig
\centering
\includegraphics[width=\textwidth]{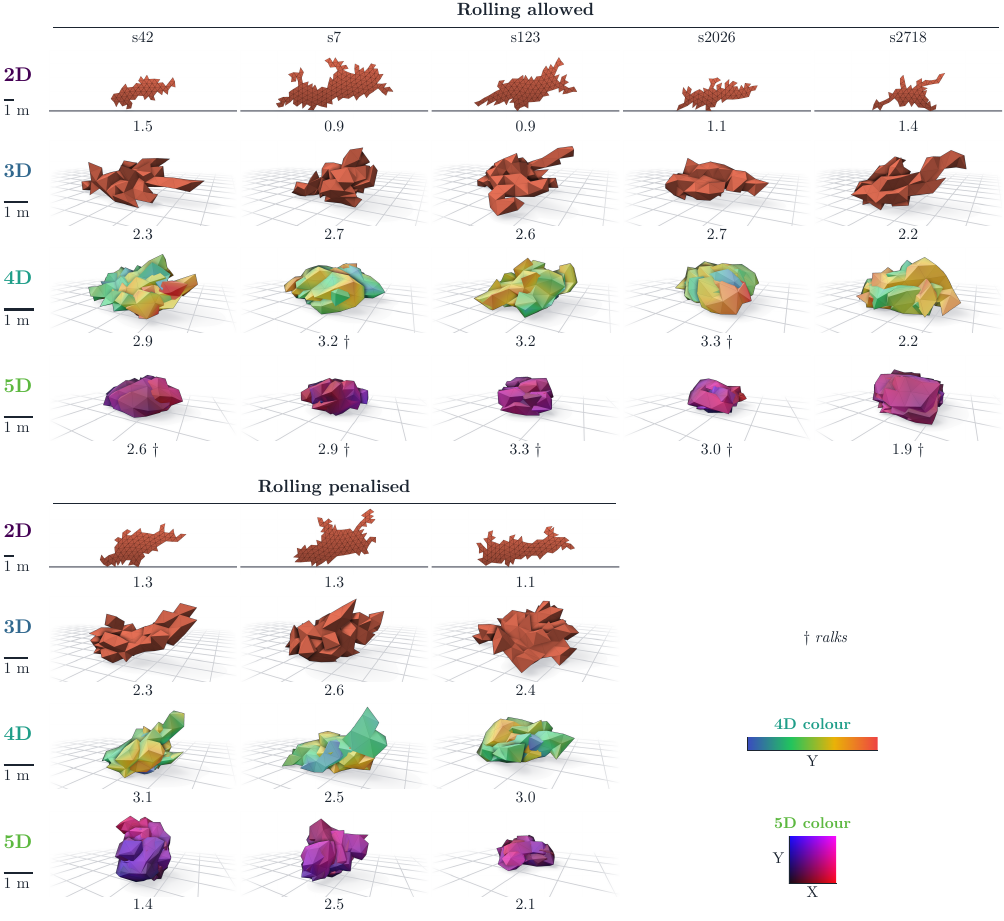}
\caption{\textbf{Every champion.} The best organism of each main run (top) and each rolling-penalised run (bottom, under the main run of the same seed); columns, seeds. Each is drawn at its greatest length along travel, touching the floor; bodies in a row share one scale (bar, 1\,m). Numbers, relative speed; \textdagger, \emph{ralks}.}
\label{fig:ed-champions}\label{fig:ed1}
\end{figure}

\phantomsection\label{sec:si-champions}\pdfbookmark[2]{S1. Every champion}{bm:sec:si-champions}
Supplementary Fig.~\ref{fig:ed-champions} shows the best organism of every run: the 20 main runs and the 12 rolling-penalised runs (\hyperref[sec:si-measures]{S13}). Their measures are in Supplementary Table~\ref{tab:ed-champions}.

\FloatBarrier
\subsubsection*{S2. Checking the physics}
\begin{figure}[!htbp]\SIfig
\centering
\includegraphics[width=\textwidth]{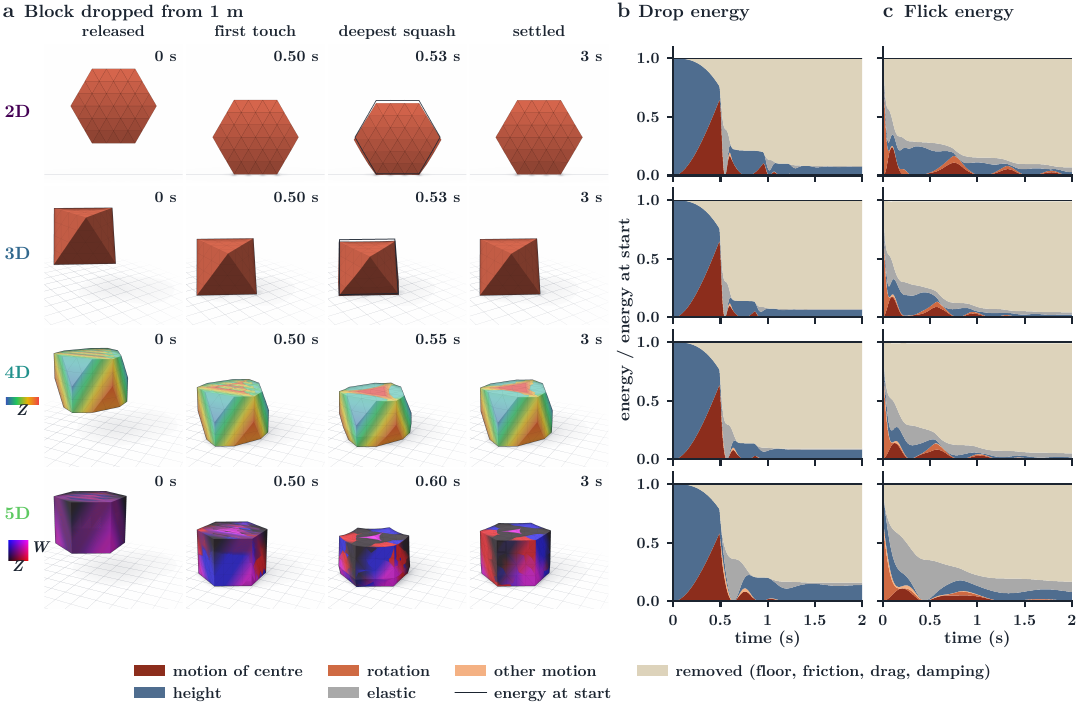}
\caption{\textbf{Physics check in every dimension.} \textbf{a}, A block, muscles off, dropped from 1\,m; 4D and 5D, hidden axes as colour. \textbf{b}, Its energy over time, stacked: motion of the centre, rotation, other motion, height, elastic, and energy removed by the floor, friction, drag and damping; line, energy at the start. \textbf{c}, The same for the block set spinning on the floor.}
\label{fig:si-validation}\label{fig:ed-physics}\label{fig:ed4}\label{fig:ed5}
\end{figure}

\phantomsection\label{sec:si-physics}\pdfbookmark[2]{S2. Checking the physics}{bm:sec:si-physics}
We check the physics with two tests in every dimension, using the settings of the reported runs and a block with its muscles off (Supplementary Fig.~\ref{fig:si-validation}). In the first the block is dropped from 1\,m (a, b). In the second it starts at rest on the floor and is set spinning, with the same rule in every dimension, to test the dynamic response of the simulator (c). Energy is conserved to about 1\% in both tests once the energy removed by the floor, friction, drag and damping is counted (b, c), and in free fall the block's momentum follows gravity and drag to one part in a million. Further checks are in \hyperref[sec:si-stepping]{S12}.

\FloatBarrier
\subsubsection*{S3. Seeing higher-dimensional bodies}\phantomsection\label{sec:si-seeing}\pdfbookmark[2]{S3. Seeing higher-dimensional bodies}{bm:sec:si-seeing}
Higher dimensions are hard to picture, particularly on a flat page. This section describes how we draw them; interactive three-dimensional views of the champions are at \url{https://ajhun.com/life-in-higher-dims.html}.

There are two ways to draw a body that has more than three dimensions. The first is to drop axes: we draw three of the body's axes and show the ones left out as colour. The whole body is then in one picture, but parts that lie apart along a hidden axis are drawn on top of each other, and only their colour tells them apart. The second is to cut: we fix a value of one hidden axis and draw only the part of the body that lies there. Nothing overlaps in a cut, but each picture holds one slice of the body, so several are needed to see all of it. Dropped axes suit a picture or a video of a whole organism, and that is how most figures in this paper draw the champions. Cuts show the shape of each part as it is. Fig.~\ref{fig:see4d} introduces cuts; here we apply both ways to the same two organisms.

\begin{figure}[!htbp]\SIfig
\centering
\includegraphics[width=\textwidth]{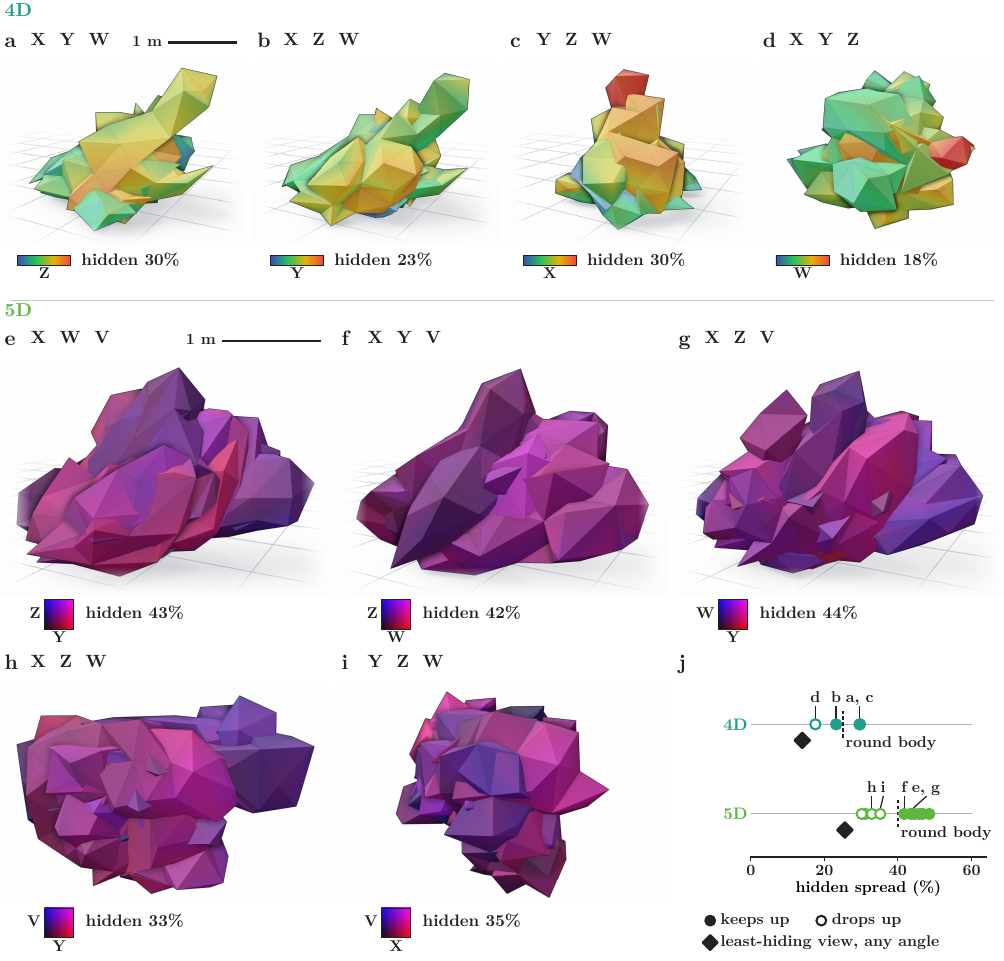}
\caption{\textbf{From four and five sides.} Two rolling-penalised champions at one moment, each at its own scale (bars, 1\,m). \textbf{a}--\textbf{d}, A 4D organism (seed 42) drawn with each choice of three of its four axes; key, the hidden axis shown as colour. \textbf{e}--\textbf{i}, A 5D organism (seed 7) drawn with five choices of three of its five axes; keys name the two hidden axes. Hidden, share of the body's spread on the hidden axes. \textbf{j}, Hidden spread over the 10-s trial for every view of both organisms.}
\label{fig:si-fivesides}\label{fig:ed3}
\end{figure}

A three-dimensional picture of a 4D body leaves one of its four axes out, and a picture of a 5D body leaves out two of its five. We draw a rolling-penalised 4D champion (seed 42) four times at one scale, each time with a different three of its four axes, and colour the body by the axis left out (Supplementary Fig.~\ref{fig:si-fivesides}a--d). We then draw a rolling-penalised 5D champion (seed 7) five times, each time with three of its five axes, and colour it by the two left out: Y in red and Z in blue whenever they are hidden, and any other hidden axis in whichever of the two colours is free (e--i). These organisms do not roll, and their limbs and lobes are easier to see than those of the rolling champions. To measure how much a view hides, we take the spread of the body's nodes about their centre over the 10-s trial and ask what share of it lies along the hidden axes, the hidden spread (j). The 4D organism hides 23 to 30\% of its spread in the three views that keep the vertical axis, close to the 25\% of a round body, and 18\% in the view without it. The 5D organism is flatter: the vertical axis holds only 10\% of its spread, so a view that keeps it hides 42 to 49\%, against 30 to 35\% for a view without it and 40\% for a round body. We keep the vertical axis, so that the ground and gravity stay in view, and show the hidden axes as colour.

\begin{figure}[!htbp]\SIfig
\centering
\includegraphics[width=\textwidth]{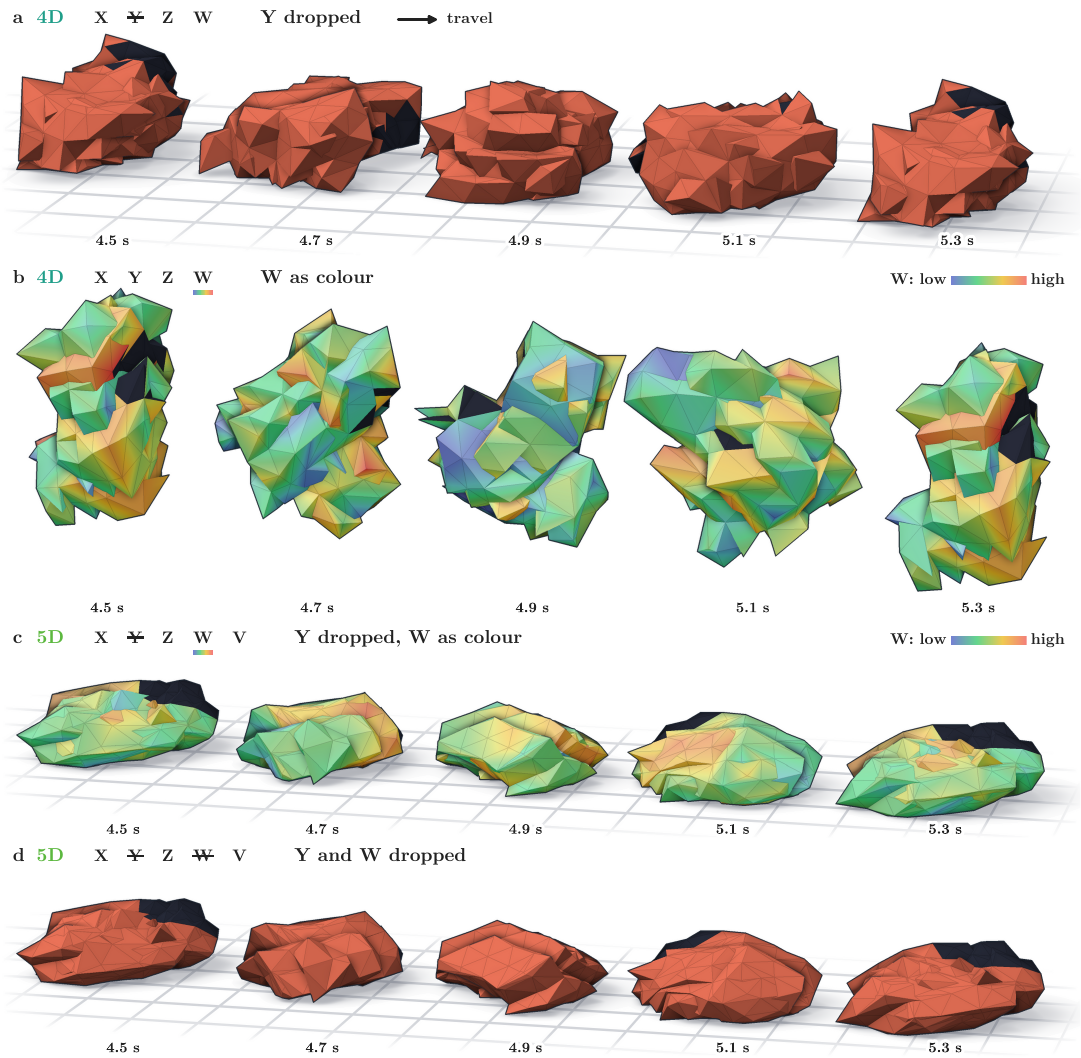}
\caption{\textbf{Dropping dimensions.} A rolling 4D organism (\textbf{a}, \textbf{b}) and 5D organism (\textbf{c}, \textbf{d}), evenly spaced along X. A struck letter is a dropped axis; an underlined one is dropped and shown as colour. In \textbf{b}, W is dropped and Z is up the page. Dark cells, one fixed patch, show the turn.}
\label{fig:ed-dropping}\label{fig:ed2}
\end{figure}

Dropping the vertical axis instead has a cost that Supplementary Fig.~\ref{fig:ed-dropping} shows for a rolling 4D and 5D organism: with the vertical axis kept the body rests on the floor, but with it dropped, cells from both ends of that axis share one place and the body seems to pass through itself.

\begin{figure}[!htbp]\SIfig
\centering
\includegraphics[width=\textwidth]{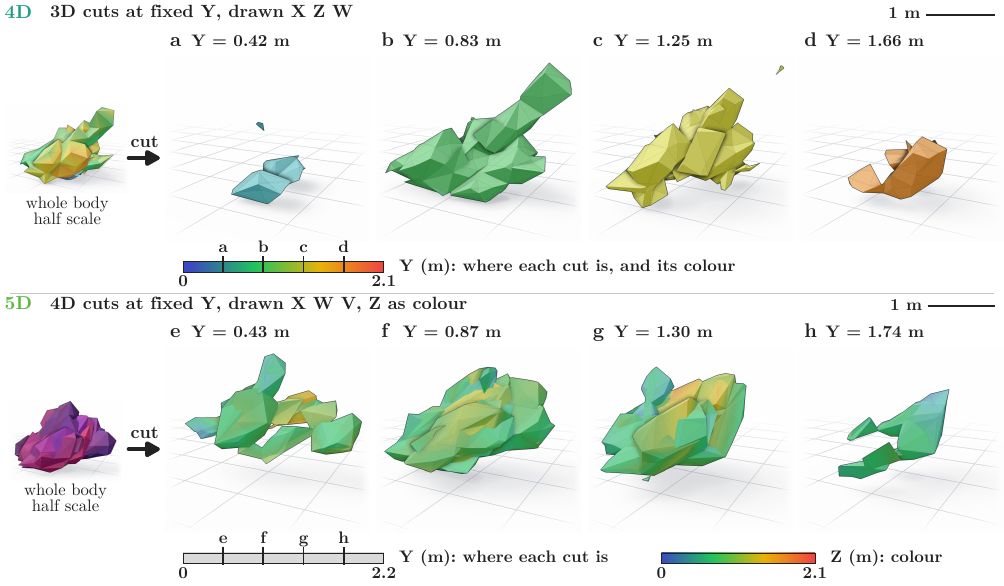}
\caption{\textbf{Cross-sections.} The two organisms of Supplementary Fig.~\ref{fig:si-fivesides} at the same moment (left, at half scale), each cut at four values of Y (strips; bars, 1\,m). \textbf{a}--\textbf{d}, The 4D organism: each cut is a 3D solid, drawn in X, Z and W and coloured by its place on Y. \textbf{e}--\textbf{h}, The 5D organism: each cut is a 4D body, drawn in X, W and V with Z as colour.}
\label{fig:si-sections}
\end{figure}

Supplementary Fig.~\ref{fig:si-sections} cuts the same two organisms at the same moment. Both are cut along Y, a sideways axis, at four evenly spaced positions: one, two, three and four fifths of the way across the body, measured from its lowest point on Y as in Fig.~\ref{fig:see4d}. A cut through the 4D organism is an ordinary three-dimensional solid. We draw it with its three axes, X, Z and W, as in Supplementary Fig.~\ref{fig:si-fivesides}b, and give each cut the colour that its place on Y has in that panel, so the four solids are that picture taken apart (a--d). A cut through the 5D organism is still a 4D body and cannot be drawn whole either. We draw it as we draw any 4D body: three of its axes, X, W and V, make the picture, and the fourth, Z, is shown as colour (e--h). Every cut is the exact cross-section of the body's cells at that value of Y, not a thin slab of its nodes. Most of each body lies near the middle of Y: the two inner cuts of the 4D organism have volumes of 0.92 and 0.85\,m$^3$, against 0.09 and 0.25\,m$^3$ for the outer two, and the inner cuts of the 5D organism are about ten times the size of its outer ones. A cut can also come out in separate pieces, as in a, c and g, although the body is one solid: the pieces join at other values of Y.

\FloatBarrier
\subsubsection*{S4. The brain}\phantomsection\label{sec:si-brain}\label{sec:S10}\pdfbookmark[2]{S4. The brain}{bm:sec:si-brain}
\begin{figure}[!htbp]\SIfig
\centering
\includegraphics[width=\textwidth]{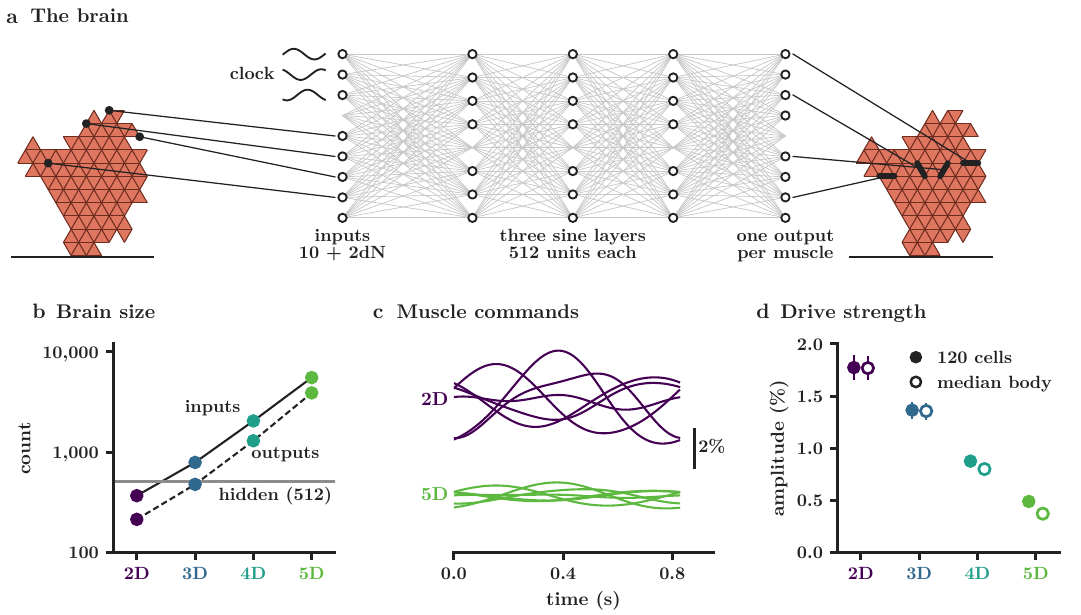}
\caption{\textbf{The brain.} \textbf{a}, Clock and node inputs, three 512-unit sine layers and one output per muscle. \textbf{b}, Inputs and outputs, median body. \textbf{c}, Six commands of new 2D and 5D brains, body at rest. \textbf{d}, Their amplitude (s.d. over a cycle, \% of rest length; mean $\pm$ s.d. of 20 draws).}
\label{fig:si-brain}\label{fig:si-brain-net}
\end{figure}

Each body has its own brain, a multilayer perceptron with sine activations\cite{sitzmann2020implicit} (Supplementary Fig.~\ref{fig:si-brain}a, where one body is drawn twice: its nodes are read on the left and its muscles driven on the right). A ten-phase clock gives it a rhythm to shape, as a central pattern generator does\cite{ijspeert2008central}; the clock and body-state inputs and the outputs that set muscle rest lengths follow DiffTaichi\cite{hu2020difftaichi}. State inputs are divided by fixed scales for each body so that they are of order one\cite{lecun1998efficient}. The hidden layers and the learning budget are the same in every dimension, but the inputs and outputs grow with the body: $10 + 2dN$ inputs for $N$ nodes in $d$ dimensions and one output per muscle, so the median trained 5D body has about 5,500 inputs and 3,900 outputs, against 370 and 215 in 2D (b). One initialisation rule\cite{sitzmann2020implicit,glorot2010understanding} is used everywhere, but because the scales of the first and last layers shrink as those layers grow, a new 5D brain drives its muscles about four times more weakly than a 2D one (c, d). This does not hold the higher dimensions back: every child starts from its parent's trained weights, so a brain is trained along its whole lineage, and evolution runs until fitness has levelled off (\hyperref[sec:si-learning]{S5}).

\FloatBarrier
\subsubsection*{S5. Learning and inheritance}\phantomsection\label{sec:si-learning}\label{sec:S11}\pdfbookmark[2]{S5. Learning and inheritance}{bm:sec:si-learning}
Every new organism is trained by back-propagating through whole 10-s rollouts\cite{werbos1990backpropagation,degrave2019differentiable,hu2020difftaichi}, as in earlier work that combined evolution with learning\cite{gupta2021embodied,strgar2024evolution} (Fig.~\ref{fig:methods-evo}B). The loss rewards forward distance and has two penalties against vibrating gaits, in the spirit of minimum-jerk motor control\cite{flash1985coordination}: one on jerky node motion and one on abrupt changes in muscle commands. The step is normalised with momentum\cite{polyak1964some,hazan2015beyond,cutkosky2020momentum}, so every update moves the weights the same distance.

\begin{figure}[!htbp]\SIfig
\centering
\includegraphics[width=\textwidth]{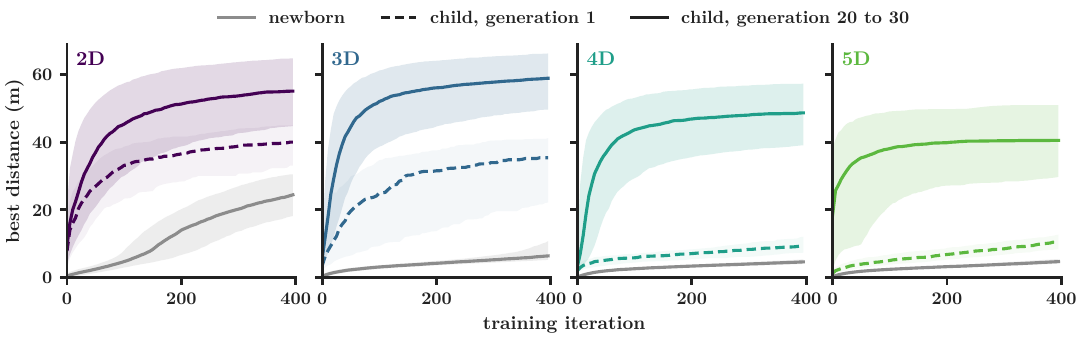}
\caption{\textbf{Learning with and without inheritance.} Best 10-s distance so far in training, for newborns and for children that inherit weights, in generation 1 and generations 20 to 30. Lines are medians, bands the middle half, of up to 1,980 bodies per dimension.}
\label{fig:si-inheritance}\label{fig:ed8}\label{fig:si-brain-train}
\end{figure}

A child inherits its parent's brain\cite{whitley1994lamarckian,jelisavcic2019lamarckian,legoff2023morpho}. Every muscle has a fixed address on the lattice, so a muscle that the child shares with its parent keeps the parent's trained weights, a new muscle starts with fresh weights, and the weights of lost muscles are dropped; a median child keeps the parent's weights for nine in ten of its muscles. Most newborns find their best weights at the very end of training (65\% of 2D and 84\% of 5D newborns in the last 50 of 400 iterations, against a third of children), so the fixed budget cuts a newborn's learning short, more often in higher dimensions (Supplementary Fig.~\ref{fig:ed-mobile}a). Children of later generations end far ahead of newborns (Supplementary Fig.~\ref{fig:si-inheritance}); this head start comes from the whole lineage's training together with better bodies, and the runs hold no comparison of a copied and a fresh brain on the same body.

\FloatBarrier
\subsubsection*{S6. Evolution and mutation}\phantomsection\label{sec:si-evolution}\label{sec:S12}\pdfbookmark[2]{S6. Evolution and mutation}{bm:sec:si-evolution}
Organisms are evolved\cite{sims1994evolving,cheney2013unshackling,kriegman2020scalable,bhatia2021evolution,gupta2021embodied} by age--fitness Pareto optimisation\cite{schmidt2010age,schmidt2011agefitness} (Fig.~\ref{fig:methods-evo}E). Survivors are taken front by front\cite{deb2002fast}, and beyond the first front no lineage may hold more than a third of the places\cite{hornby2006alps}; the first front of the organisms trained from scratch, which includes the fittest of them, is always kept, so newborns need only beat each other\cite{hornby2006alps,cheney2018scalable}. A re-implementation of these rules reproduces the recorded survivors in all 360 generations of the 12 runs whose survivor lists are archived. Generation 0 trains 36 newborns; every later generation trains 36 children of the 18 survivors and 12 new newborns. Each child has one parent and one of six mutation operators, which add or remove whole cells\cite{hiller2012automatic} (Supplementary Table~\ref{tab:si-operators}); there is no crossover. A parent is drawn from the first front of the survivors with probability 0.35, from the second front with probability 0.25, and from all survivors otherwise. Bodies, parents and mutations follow the run seed; initial weights do not.

\begin{table}[!htbp]\SItab
\centering\small
\caption{\textbf{The six mutation operators.} Each child gets one, drawn with the probability shown. $m$ is the parent's number of cells. Sizes are nominal: the 80--320 cell range limits them, and repairs can add cells.}
\label{tab:si-operators}
\begin{tabular}{@{}llp{6.6cm}p{2.8cm}r@{}}
\toprule
 No. & Operator & What it does & Cells changed & Probability \\
\midrule
1 & Limb & Grows one limb from a random boundary cell, adding at each step the outermost cell next to the limb. & $\max(4, 0.10\,m)$ & 0.18 \\
2 & Add & Single-cell steps at scattered boundary sites: 90\% add the outermost free cell, 10\% remove a boundary cell. & $\max(3, 0.08\,m)$ & 0.18 \\
3 & Remove & As Add, with 10\% additions and 90\% removals of boundary cells whose loss keeps the body connected. & $\max(3, 0.08\,m)$ & 0.18 \\
4 & Remodel & As Add, with half additions and half removals. & $\max(4, 0.13\,m)$ & 0.14 \\
5 & Graft and prune & Grows a limb at one site and removes as many cells in one block around the boundary cell farthest from the limb. & $\max(3, 0.10\,m)$ each way & 0.14 \\
6 & Amputate & Removes one connected block of the boundary cells nearest a random boundary cell. & $\max(4, 0.10\,m)$ & 0.18 \\
\bottomrule
\end{tabular}
\end{table}

\begin{figure}[!htbp]\SIfig
\centering
\includegraphics[width=\textwidth]{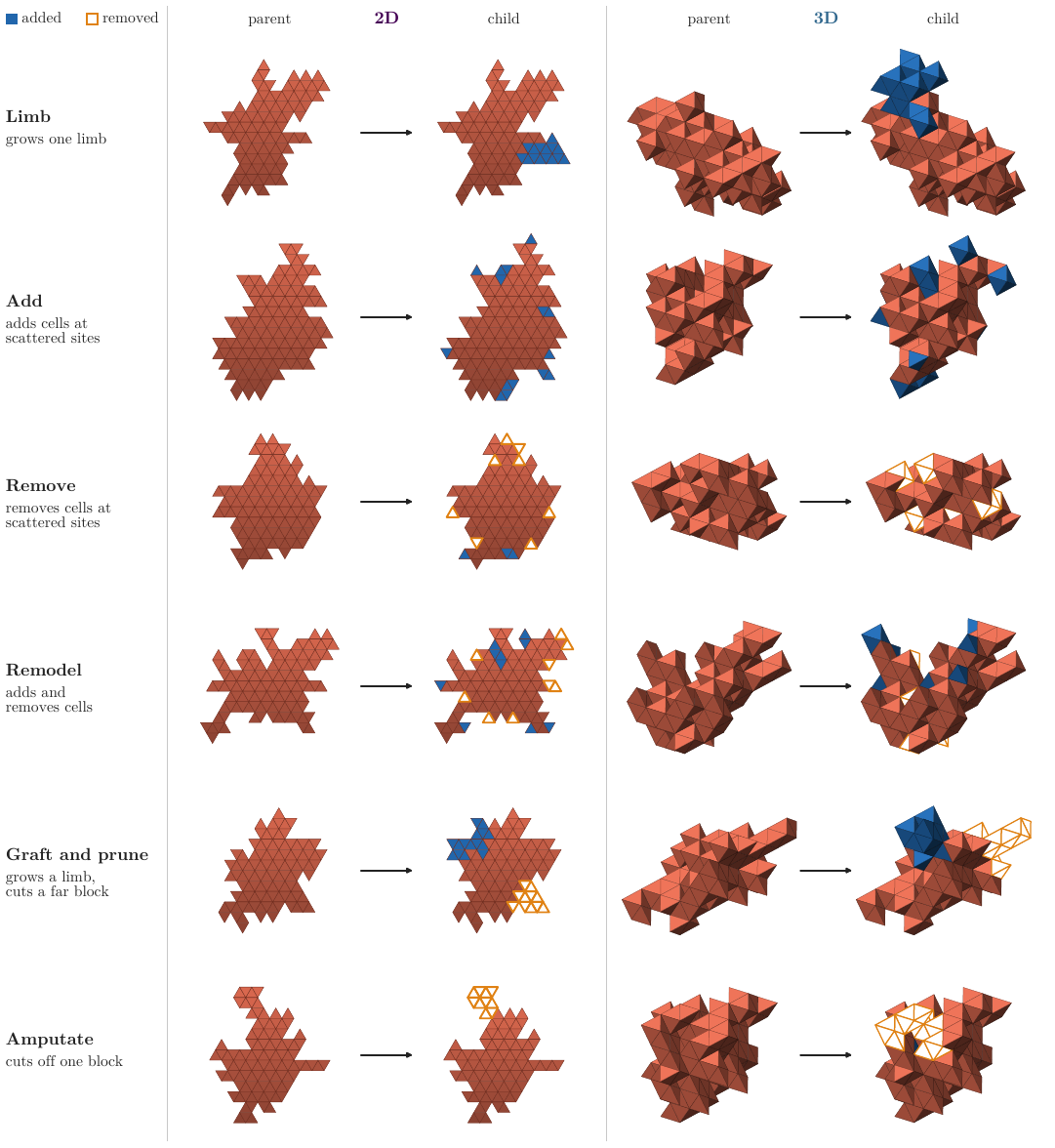}
\caption{\textbf{The six mutation operators.} Each row shows one operator (Supplementary Table~\ref{tab:si-operators}) on a parent from the reported runs and the child it produced, 2D left and 3D right, each pair at one scale. Blue, cells added; orange outlines, cells removed. In 3D, repair adds a few cells.}
\label{fig:si-mutations}\label{fig:si-mutation-ops}
\end{figure}

Supplementary Fig.~\ref{fig:si-mutations} shows each operator on a 2D and a 3D parent from the reported runs; the same rules apply in 4D and 5D.

The operators remove about the same number of cells in every dimension, but the repairs that keep a body solid add more cells in higher dimensions: a median limb child gains 15 cells in 2D and 51 in 5D. A child whose list of cells would exceed 320 keeps its parent's body and is trained again on it. This stops the computational cost from growing without limit and still allows exploration, because the body stays in the population and can mutate and learn again later. It happened to 27\% of children in 5D and to fewer than one in twenty elsewhere: it is more common in higher dimensions because the larger repairs there send bodies over the limit more often, and many 5D lineages descend from newborns already near the cap.

\FloatBarrier
\subsubsection*{S7. Cells}\phantomsection\label{sec:si-cells}\label{sec:S1}\pdfbookmark[2]{S7. Cells}{bm:sec:si-cells}
A genome is a list of cells, each given by its type $k$ and its position on the lattice in integer coordinates that sum to zero (Supplementary Fig.~\ref{fig:ed-bodies}a, b). Corners that cells share become one node and shared edges one muscle, and every edge of every cell type is a muscle of the same rest length. Supplementary Table~\ref{tab:si1} gives the size and mass of each cell type. Types $k$ and $d{+}1{-}k$ are mirror images of each other, with the same size and mass, so each pair is listed once. The different cell types exist only so that the cells pack with no gaps; they are not controlled differently, because all control is at the level of the muscle.

\begin{table}[!htbp]\SItab
\centering
\caption{\textbf{The cell types.} Edges are muscles of rest length 0.48\,m; elements are the simplices a cell is split into. Mass per cell in simulation units: $18\times$ volume $\times$ the mass scale of the dimension (0.095, 0.37, 1.0, 4.5 in 2D--5D).}
\label{tab:si1}
\small
\begin{tabular}{rrlrrrrr}
\toprule
$d$ & $k$ & cell & vertices & edges & elements & volume (m$^d$) & mass per cell \\
\midrule
2 & 1, 2 & triangle & 3 & 3 & 1 & 0.0998 & 0.171 \\
\addlinespace[2pt]
3 & 1, 3 & tetrahedron & 4 & 6 & 1 & 0.0130 & 0.0868 \\
 & 2 & octahedron & 6 & 12 & 4 & 0.0521 & 0.347 \\
\addlinespace[2pt]
4 & 1, 4 & 5-cell & 5 & 10 & 1 & 0.00124 & 0.0223 \\
 & 2, 3 & rectified 5-cell & 10 & 30 & 11 & 0.0136 & 0.245 \\
\addlinespace[2pt]
5 & 1, 5 & 5-simplex & 6 & 15 & 1 & 0.0000919 & 0.00745 \\
 & 2, 4 & rectified 5-simplex & 15 & 60 & 26 & 0.00239 & 0.194 \\
 & 3 & birectified 5-simplex & 20 & 90 & 66 & 0.00607 & 0.492 \\
\bottomrule
\end{tabular}
\end{table}

\FloatBarrier
\subsubsection*{S8. Solid bodies and body size}
\begin{figure}[!htbp]\SIfig
\centering
\includegraphics[width=\textwidth]{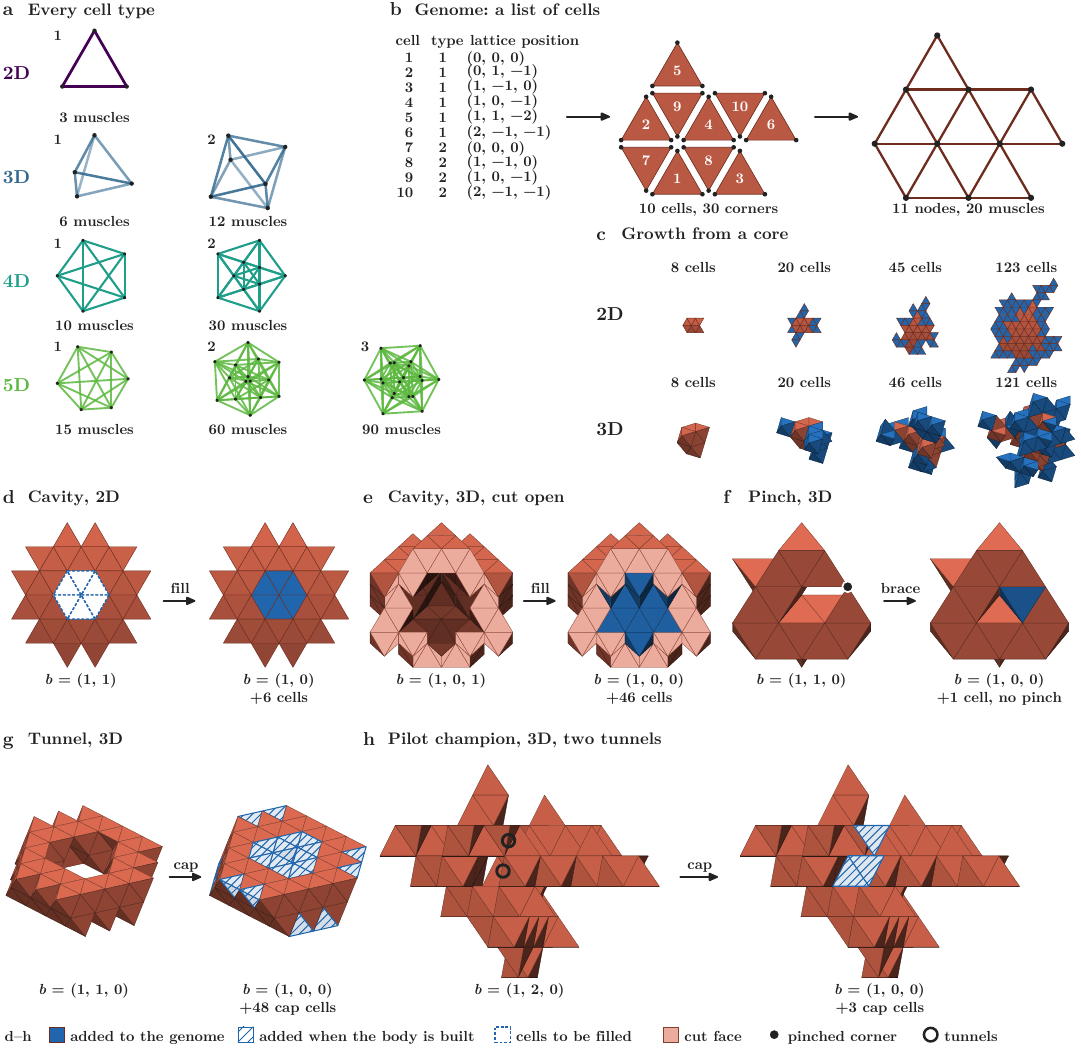}
\caption{\textbf{Bodies, defects and repairs.} \textbf{a}, Every cell type, each mirror pair shown once. \textbf{b}, A genome lists cells. \textbf{c}, Growth from a core; blue, added. \textbf{d}--\textbf{h}, Repairs of a cavity in 2D and in 3D (e, cut in half), a pinch where two parts meet at one corner (f) and tunnels (g, h); $b$, Betti numbers; hatched, caps added at build.}
\label{fig:ed-bodies}\label{fig:ed6}\label{fig:ed7}
\end{figure}

\phantomsection\label{sec:si-solid}\label{sec:S2}\label{sec:S3}\pdfbookmark[2]{S8. Solid bodies and body size}{bm:sec:si-solid}
Every simulated body is one facet-connected piece (I1)\cite{tarjan1972depth}, has the homology of a ball, with no cavity or tunnel (I2)\cite{munkres1984elements,hatcher2002algebraic,edelsbrunner2010computational}, and has no pinch (I3)\cite{edelsbrunner2010computational}. A cavity is a sealed hollow inside the body (Supplementary Fig.~\ref{fig:ed-bodies}d, e), a tunnel is a hole right through it (g, h), and a pinch is an edge or vertex where two parts of the body only touch (f), which would act as a free hinge that no muscle drives. Repairs only add cells. On a mutant, cavities are filled first; the mutant then reverts to its parent unless it is one facet-connected piece, and each pinch is braced with a cell from the lattice around it, or the mutant reverts if no brace closes it. In 2D a pinch on a body of one piece always encloses a hole, so filling the hole removes it.

\begin{figure}[!htbp]\SIfig
\centering
\includegraphics[width=\textwidth]{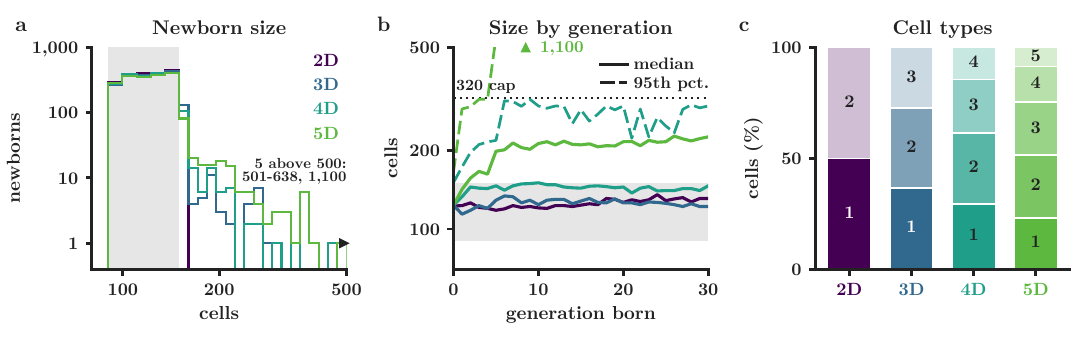}
\caption{\textbf{Bodies in the reported runs.} \textbf{a}, Newborn size; grey, target; five newborns above 500 cells are off scale (501--638 and 1,100). \textbf{b}, Size by generation born: median (solid), 95th percentile (dashed, 4D and 5D); dotted, 320-cell cap on mutants. \textbf{c}, Cell types (1 and $d$, mirror-image simplices; others, filler cells).}
\label{fig:si-bodies}\label{fig:si3}
\end{figure}

Supplementary Fig.~\ref{fig:si-bodies} shows how large the evolved bodies were and what they were made of. Newborns grow from an 8-cell core, one cell at a time, to a target drawn uniformly from 90 to 150 cells, and are then made into solid balls, which can add many cells (Supplementary Fig.~\ref{fig:si-bodies}a). Equal cell budgets give equal material, not equal length, because $N$ cells span only about $N^{1/d}$ along each axis (Supplementary Fig.~\ref{fig:si-measures}a), and equal material holds only for newborns: the 4D and 5D champions have about twice as many cells as the 2D and 3D ones (Supplementary Table~\ref{tab:ed-champions}).

Mutation works on the list of cells, and the list is capped at 320 cells in every dimension: a mutant whose list would exceed it keeps its parent's body, and no operator removes cells below 80. Tunnels are capped only when a body is built for simulation, and the cells this adds are not written back to the list, so a body after repair can be larger than its list as mutated. This never happens in 2D, rarely in 3D and 4D, and most in 5D, where capping a tunnel takes the most cells: 0\%, 0.05\%, 1.1\% and an estimated 26\% of bodies after repair have more than 320 cells in 2D to 5D. Newborns are not capped, so a large newborn can found a large lineage: in one 5D run a newborn of 1,100 cells founded the lineage of that run's champion. We rebuilt every body of the 20 runs from its list; no repair reached its six-round limit, every rebuilt body passed the tests above again, and its node count equals the archived one, so the rebuilt body is the one that was simulated.

\FloatBarrier
\subsubsection*{S9. What changes with dimension}\phantomsection\label{sec:si-dims}\label{sec:S6}\pdfbookmark[2]{S9. What changes with dimension}{bm:sec:si-dims}
Almost every setting is the same in every dimension (Supplementary Table~\ref{tab:ed-settings}). Two change by rule, the spring scale and the mass scale, for the reasons given in Methods (Supplementary Table~\ref{tab:si-phys-dims}). The mass scale was set once, on one champion per dimension under an earlier version of the simulator, to hold the ratio of the greatest muscle force to body weight near its 4D value; on the reported bodies it narrows the spread of that ratio from about twentyfold to about 2.5-fold, a range small enough that evolution should be the larger factor in what the bodies of each dimension can do.

\begin{table}[!htbp]\SItab
\centering\small
\caption{\textbf{What differs between dimensions.} The settings chosen for each dimension, and what each is for. Every other setting is the same in all runs (Supplementary Table~\ref{tab:ed-settings}).}
\label{tab:si-phys-dims}
\begin{tabular}{@{}lrrrrl@{}}
\toprule
 & 2D & 3D & 4D & 5D & \\
\midrule
Spring scale $s_d$ & 20 & 10 & 5 & 2.5 & keeps muscle stiffness per cell level \\
Mass scale & 0.095 & 0.37 & 1.0 & 4.5 & keeps muscle force over weight level \\
Self-contact samples per facet & 7 & 10 & 15 & 15 & search detail; same contact law \\
Self-contact pairs rebuilt every (steps) & 1 & 12 & 12 & 12 & search detail; same contact law \\
\bottomrule
\end{tabular}
\end{table}

\begin{table}[!htbp]\SItab
\centering
\caption{\textbf{Settings shared by all dimensions.} Every main and rolling-penalised run uses these values; the rolling-penalised runs differ only in the rolling penalty.}
\label{tab:ed-settings}\label{tab:constant}
\small
\setlength{\tabcolsep}{4pt}
\begin{tabular}{@{}p{0.5\linewidth}p{0.44\linewidth}@{}}
\toprule
\textbf{Setting} & \textbf{Value} \\
\midrule
\multicolumn{2}{@{}l}{\emph{Body}}\\
\hspace{1em}Cell edge (rest length of every muscle) & 0.48\,m \\
\hspace{1em}Density of the material, before the mass scale & 18 \\
\hspace{1em}Size of a new random body & 90--150 cells \\
\hspace{1em}Size limits under mutation & 80--320 cells \\
\hspace{1em}Body shape & one solid piece, no cavities or tunnels \\
\multicolumn{2}{@{}l}{\emph{Material, muscles and world}}\\
\hspace{1em}Elastic material (stable neo-Hookean), Lam\'e $\mu$, $\lambda$ & 1,200, 4,800 \\
\hspace{1em}Muscle stiffness $k$, damping $c$ (times spring scale) & 48, 2.6 \\
\hspace{1em}Muscle command range & $\pm$40\% of rest length \\
\hspace{1em}Gravity (on the last axis) & 9.8\,m\,s$^{-2}$ \\
\hspace{1em}Ground stiffness, damping (per unit mass) & 24,000, 240 \\
\hspace{1em}Friction coefficient (static, per horizontal axis) & 1.5 \\
\hspace{1em}Drag (per unit mass) & 1 \\
\hspace{1em}Self-contact radius, stiffness & 0.12, 400 \\
\hspace{1em}Damping cap; minimum node mass & $\gamma\Delta t \le 1.5$; 8\% of mean \\
\multicolumn{2}{@{}l}{\emph{Time}}\\
\hspace{1em}Episode; control rate; physics rate & 10\,s; 120\,Hz; 1,440\,Hz \\
\multicolumn{2}{@{}l}{\emph{Brain and learning}}\\
\hspace{1em}Network hidden layers & 3 $\times$ 512, sine units \\
\hspace{1em}Internal clock & 10 sine signals, 1.2\,Hz \\
\hspace{1em}Inputs normalised per body & yes \\
\hspace{1em}Learning steps per organism & 400 \\
\hspace{1em}Step length; momentum & 0.025; 0.9 \\
\hspace{1em}Penalty on jerky motion; on fast command changes & 16,000; 10,000 \\
\hspace{1em}Penalty on rolling & off; $6\,\Theta^2$ subtracted from distance in the rolling-penalised runs ($\Theta$, net turns in the plane of travel and gravity) \\
\multicolumn{2}{@{}l}{\emph{Evolution}}\\
\hspace{1em}Start newborns; per generation: mutants, new newborns & 36; 36 and 12 \\
\hspace{1em}Survivors per generation; generations & 18; 30 \\
\hspace{1em}Selection & age--fitness Pareto \\
\hspace{1em}Largest share of survivors from one lineage & one third \\
\hspace{1em}Seeds per dimension & 5 main; 3 rolling-penalised \\
\bottomrule
\end{tabular}
\end{table}

\paragraph{Mass floor.} No node may be lighter than 8\% of the body's mean node mass. A very light node joined by stiff muscles would make the time step unstable, so lighter nodes are raised, with the mass taken from heavier nodes so that the total is unchanged. The floor touches no node in 2D and 3D, about one node in twenty in 4D and one in fifty in 5D, and moves at most 0.2\% of a body's mass.

\subsubsection*{S10. Material and muscles}\phantomsection\label{sec:si-material}\label{sec:S4}\label{sec:S5}\pdfbookmark[2]{S10. Material and muscles}{bm:sec:si-material}
Each node is a point mass. One code generator emits the Taichi kernels for any $d$, so the 2D to 5D simulators share all their code, and DiffTaichi differentiates them\cite{hu2019taichi,hu2020difftaichi}. The solid is a stable neo-Hookean material without the logarithmic term\cite{smith2018stable}, chosen because it stays well behaved when an element is squashed flat or turned inside out: $P=\mu F+\lambda(J-\alpha)\operatorname{cof}F$, $\alpha=1+\mu/\lambda$, nodal forces $-V_0PD_m^{-\top}$\cite{sifakis2012fem}, with $\mu=1{,}200$ and $\lambda=4{,}800$ in every dimension so that the material law is not tuned per dimension.

Every spring is a muscle, $f=s_d\left[k(\ell-\ell_0(1+a))+c\,\dot\ell\right]$ with $k=48$, $c=2.6$ and command $a\in[-0.4,0.4]$, as in DiffTaichi\cite{hu2020difftaichi}; the spring scale $s_d$ is the per-dimension rule of \hyperref[sec:si-dims]{S9}. Because the explicit step diverges when a node is damped too hard for its mass, each node's damping rate $\gamma_n=\sum_{s\ni n}s_dc/m_n$ is capped at $\gamma_n\Delta t\le1.5$: each muscle's damping is scaled by the smaller of its two end nodes' factors, and elastic forces are untouched. The cap never acts in 2D and keeps 85\% or more of nominal muscle damping in every other dimension.

\FloatBarrier
\subsubsection*{S11. Contact}\phantomsection\label{sec:si-contact}\label{sec:S7}\label{sec:S8}\pdfbookmark[2]{S11. Contact}{bm:sec:si-contact}
The ground is the plane $x_d=\delta_0=0.014$\,m, with gravity along $-x_d$. Each node feels a penalty force\cite{moore1988collision} $N=m\max\!\left(0,\,k_g(\delta+\delta_+^2/\delta_0)+c_g\max(0,-\dot x_d)\right)$, with $\delta=\delta_0-x_d$, $\delta_+=\max(\delta,0)$, $k_g=24{,}000\,\mathrm{s^{-2}}$ and $c_g=240\,\mathrm{s^{-1}}$; a node carrying only its own weight sinks 0.40\,mm. Friction is static: it is the force that stops the node's horizontal velocity within one step\cite{karnopp1985computer,bridson2002robust}, limited on each horizontal axis to $\mu N$\cite{stewart1996implicit,anitescu1997formulating}. The coefficient is $\mu=1.5$ in every dimension. We raised it above the value of about 1 typical of a rubbery solid on a rough floor because friction here acts only on the few nodes that touch the ground, whereas a real body grips over a much larger surface.

Self-contact uses the incremental-potential-contact barrier\cite{li2020incremental} $b(r)=-\kappa(r-\hat r)^2\ln(r/\hat r)$ for $r<\hat r$, $\hat r=0.24$\,m (twice the contact radius of 0.12\,m), $\kappa=400$ (not scaled with mass), between points sampled on boundary facets; samples on facets that share a node or muscle are excluded. In 4D and 5D the samples are farther apart, and the barrier at the widest gap between them is weaker than one muscle at full strength (0.68 and 0.75 times its force on a compact 120-cell body, against 3.7 and 2.2 times in 2D and 3D), so self-contact reduces self-overlap but does not prevent all of it. Candidate pairs come from a spatial hash\cite{teschner2003optimized}; full buckets are truncated silently. Each body's position step, but not its velocity, is scaled by one factor $\alpha\le1$ chosen so that, at start-of-step velocities, no listed pair outside the barrier band would enter it\cite{tang2009c2a}. In passive drops this shortens 0 to 4\% of steps; we did not measure it in training.

\FloatBarrier
\subsubsection*{S12. Time stepping and remaining checks}\phantomsection\label{sec:si-stepping}\label{sec:S9}\pdfbookmark[2]{S12. Time stepping and remaining checks}{bm:sec:si-stepping}
Every node feels linear drag $-m\gamma\dot{\mathbf x}$, $\gamma=1\,\mathrm{s^{-1}}$, on every axis; at champion speeds this is about three quarters of body weight, a speed scale shared by all dimensions. Nodes advance by semi-implicit Euler\cite{hairer2006geometric} at $\Delta t=1/1{,}440$\,s in single precision. The brain reads the state once every twelve steps (120\,Hz) and its commands hold in between. The damping cap (\hyperref[sec:si-material]{S10}) and the mass floor (\hyperref[sec:si-dims]{S9}) keep the scheme from diverging.

Evolved champions dropped like the block of \hyperref[sec:si-physics]{S2} keep the energy account to within 4\% of the energy at release, and almost all of the gain comes in steps that the self-contact safeguard shortens. One CPU replay of each of the 20 champions reproduced its fitness to within 2\% (Supplementary Table~\ref{tab:ed-champions}). We did not run a finite-difference gradient check or a time-step convergence test.

\FloatBarrier
\subsubsection*{S13. Measures, rolling and \emph{ralking}}\phantomsection\label{sec:si-measures}\label{sec:S13}\pdfbookmark[2]{S13. Measures, rolling and ralking}{bm:sec:si-measures}
\begin{figure}[!htbp]\SIfig
\centering
\includegraphics[width=\textwidth]{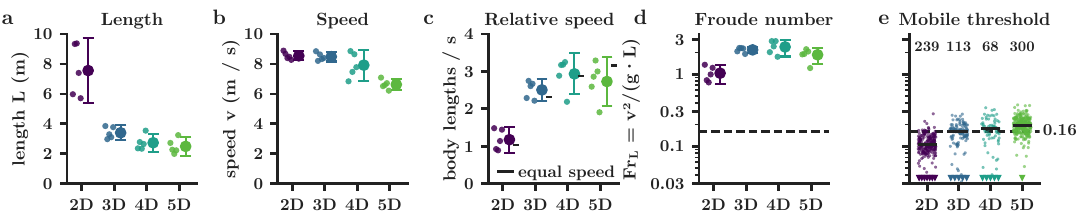}
\caption{\textbf{Length, speed and Froude number.} \textbf{a}--\textbf{d}, Champions' length, speed, relative speed and $\mathrm{Fr}_L$ (points, runs; mean, 95\% interval); \textbf{c}, ticks, if speeds were equal. \textbf{e}, $\mathrm{Fr}_L$ of rolling-penalised organisms covering 18--22\,m in 10\,s (bars, medians; numbers, organisms); dashed, pooled median, the mobile threshold.}
\label{fig:si-measures}\label{fig:si-meas-froude}\label{fig:si-meas-lineage}
\end{figure}

\begin{figure}[!htbp]\SIfig
\centering
\includegraphics[width=\textwidth]{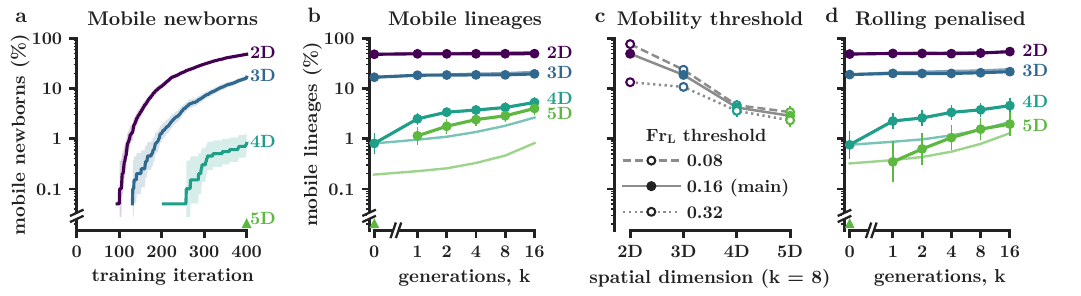}
\caption{\textbf{Mobile newborns and lineages.} \textbf{a}, Mobile newborns ($\mathrm{Fr}_L \geq 0.16$) by training iteration. \textbf{b}, Lineages with a mobile member within $k$ generations; thin lines, chance at the newborn rate. \textbf{c}, As \textbf{b} at $k = 8$ for three thresholds. \textbf{d}, As \textbf{b} with rolling penalised (three runs). Triangles, none mobile; bands and bars, 95\% Wilson intervals.}
\label{fig:ed-mobile}\label{fig:ed9}\label{fig:ed10}
\end{figure}

\paragraph{Measures.} A run's champion is its organism with the highest fitness over all generations, and its measures come from the same rollout that gave its fitness. Drag and friction are the same in every dimension, so the champions' speeds differ little, while under the fixed cell budget their bodies get shorter with dimension (Supplementary Fig.~\ref{fig:si-measures}a, b). Relative speed $v/L$ and the Froude number $\mathrm{Fr}_L$ therefore more than double from 2D to 4D, and drop back in 5D, where speed falls faster than length (c, d). If every dimension had the same speed, relative speed would already differ between dimensions about as much as it does (c, ticks), so measures scaled by size rank the dimensions largely by body length, and we report them beside speed and distance. A body is mobile if its $\mathrm{Fr}_L$ is at least that of a typical body travelling about 20\,m in 10\,s: the threshold, 0.16, is the median $\mathrm{Fr}_L$ of all organisms with fitness 18 to 22 in the rolling-penalised trials, pooled over dimensions (e). Every champion lies far above it, and halving or doubling it changes the share of mobile lineages but not its fall with dimension (Supplementary Fig.~\ref{fig:ed-mobile}c). In 2D and 3D the share of lineages that are mobile within eight generations is close to the share of mobile newborns; in 4D and 5D, where almost no newborn is mobile, evolution adds a few per cent (b). The rolling-penalised trials show the same fall with dimension (d).

\begin{figure}[!htbp]\SIfig
\centering
\includegraphics{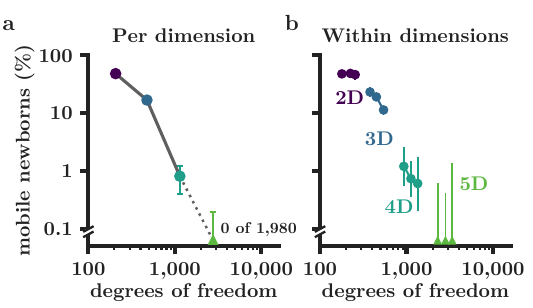}
\caption{\textbf{Mobility against degrees of freedom.} \textbf{a}, Share of newborns mobile against their mean number of muscles (mean, 95\% interval over five runs). \textbf{b}, Newborns binned by number of muscles (bins of at least 100; 95\% Wilson intervals). Triangles, none mobile. 1,980 newborns per dimension.}
\label{fig:si-mobile-dof}
\end{figure}

Mobility falls with degrees of freedom both between and within dimensions (Supplementary Fig.~\ref{fig:si-mobile-dof}): within 3D, the third of newborns with the most muscles is mobile half as often as the third with the fewest. Degrees of freedom alone do not explain the fall between dimensions. The dimensions barely overlap in muscles per body, and one logistic curve in the logarithm of the muscle count, fitted to the 2D to 4D newborns, expects about three times as many mobile 4D newborns as there are; letting the dimension shift the curve improves the fit (likelihood ratio, $p < 10^{-13}$).

\begin{table}[!htbp]\SItab
\centering
\caption{\textbf{Every run's champion.} The 20 main and 12 rolling-penalised runs. Muscles, those the brain drives (degrees of freedom); relative speed, $v/L$; $\mathrm{Fr}_L=v^2/(gL)$. Turns, net rotations in 10\,s in the plane of travel and gravity (rigid-rotation fit; 2D main champions not measured). Replay, CPU-replay distance.}
\label{tab:ed-champions}
\footnotesize
\setlength{\tabcolsep}{4.5pt}
\begin{tabular}{@{}rrlrrrrrrrrr@{}}
\toprule
Dim. & Seed & Campaign & Cells & Muscles & \shortstack{Distance\\(m)} & \shortstack{Speed\\(m\,s$^{-1}$)} & \shortstack{Length\\(m)} & \shortstack{Rel. speed\\($L\,\mathrm{s}^{-1}$)} & $\mathrm{Fr}_L$ & Turns & \shortstack{Replay\\(m)} \\
\midrule
2D & 42 & main & 80 & 143 & 79.0 & 8.89 & 5.98 & 1.49 & 1.35 & -- & 78.7 \\
2D & 7 & main & 220 & 382 & 79.8 & 8.68 & 9.34 & 0.93 & 0.82 & -- & 81.3 \\
2D & 123 & main & 162 & 281 & 78.4 & 8.40 & 9.37 & 0.90 & 0.77 & -- & 78.0 \\
2D & 2026 & main & 102 & 185 & 76.9 & 8.48 & 7.40 & 1.14 & 0.99 & -- & 77.2 \\
2D & 2718 & main & 80 & 148 & 75.8 & 8.28 & 5.72 & 1.45 & 1.22 & -- & 76.0 \\
\addlinespace[2pt]
3D & 42 & main & 81 & 356 & 81.2 & 8.85 & 3.86 & 2.29 & 2.07 & 0.05 & 81.1 \\
3D & 7 & main & 119 & 480 & 77.0 & 8.21 & 2.98 & 2.75 & 2.30 & 0.01 & 76.7 \\
3D & 123 & main & 107 & 477 & 78.8 & 8.64 & 3.31 & 2.61 & 2.30 & 0.10 & 78.8 \\
3D & 2026 & main & 81 & 340 & 76.0 & 8.33 & 3.12 & 2.67 & 2.27 & 0.00 & 76.0 \\
3D & 2718 & main & 114 & 471 & 76.2 & 8.40 & 3.78 & 2.22 & 1.90 & 0.18 & 76.2 \\
\addlinespace[2pt]
4D & 42 & main & 190 & 1{,}689 & 63.5 & 6.84 & 2.37 & 2.89 & 2.02 & 0.07 & 63.6 \\
4D & 7 & main & 148 & 1{,}610 & 80.7 & 8.86 & 2.79 & 3.17 & 2.87 & 11.38 & 80.7 \\
4D & 123 & main & 169 & 1{,}423 & 68.8 & 7.47 & 2.35 & 3.18 & 2.43 & 0.11 & 68.9 \\
4D & 2026 & main & 306 & 2{,}128 & 78.2 & 8.65 & 2.66 & 3.25 & 2.87 & 9.81 & 78.2 \\
4D & 2718 & main & 183 & 1{,}597 & 70.4 & 7.79 & 3.55 & 2.19 & 1.74 & 0.15 & 70.3 \\
\addlinespace[2pt]
5D & 42 & main & 239 & 7{,}164 & 63.9 & 7.09 & 2.73 & 2.59 & 1.88 & 10.74 & 63.8 \\
5D & 7 & main & 231 & 4{,}641 & 57.8 & 6.52 & 2.28 & 2.86 & 1.90 & 12.56 & 57.6 \\
5D & 123 & main & 190 & 3{,}563 & 56.6 & 6.59 & 2.00 & 3.29 & 2.22 & 10.94 & 56.5 \\
5D & 2026 & main & 177 & 3{,}088 & 59.2 & 6.72 & 2.24 & 3.00 & 2.06 & 11.73 & 59.5 \\
5D & 2718 & main & 1{,}100 & 12{,}108 & 54.6 & 6.22 & 3.25 & 1.91 & 1.21 & 7.96 & 54.4 \\
\midrule
2D & 42 & rolling penalised & 131 & 225 & 74.3 & 8.07 & 6.40 & 1.26 & 1.04 & 0.02 & 74.1 \\
2D & 7 & rolling penalised & 171 & 295 & 81.1 & 8.73 & 6.72 & 1.30 & 1.16 & 0.00 & 81.4 \\
2D & 123 & rolling penalised & 149 & 259 & 86.7 & 9.51 & 8.55 & 1.11 & 1.08 & 0.04 & 87.1 \\
\addlinespace[2pt]
3D & 42 & rolling penalised & 82 & 373 & 77.9 & 8.34 & 3.60 & 2.32 & 1.97 & 0.02 & 78.7 \\
3D & 7 & rolling penalised & 170 & 640 & 76.6 & 8.25 & 3.11 & 2.65 & 2.23 & 0.02 & 76.7 \\
3D & 123 & rolling penalised & 189 & 754 & 75.8 & 8.25 & 3.45 & 2.39 & 2.01 & 0.04 & 75.7 \\
\addlinespace[2pt]
4D & 42 & rolling penalised & 119 & 1{,}113 & 69.5 & 7.56 & 2.44 & 3.10 & 2.39 & 0.12 & 69.7 \\
4D & 7 & rolling penalised & 161 & 1{,}437 & 70.8 & 7.75 & 3.04 & 2.55 & 2.01 & 0.10 & 71.1 \\
4D & 123 & rolling penalised & 175 & 1{,}503 & 71.0 & 7.68 & 2.58 & 2.98 & 2.33 & 0.11 & 71.1 \\
\addlinespace[2pt]
5D & 42 & rolling penalised & 298 & 5{,}716 & 39.7 & 4.40 & 3.07 & 1.44 & 0.64 & 0.09 & 39.7 \\
5D & 7 & rolling penalised & 258 & 4{,}804 & 49.0 & 5.52 & 2.23 & 2.48 & 1.39 & 0.06 & 48.8 \\
5D & 123 & rolling penalised & 138 & 2{,}778 & 47.0 & 5.37 & 2.61 & 2.06 & 1.13 & 0.06 & 46.9 \\
\bottomrule
\end{tabular}
\par\smallskip\raggedright\footnotesize Distance is the stored fitness; for rolling-penalised champions it is net of the rolling penalty (Supplementary Table~\ref{tab:ed-settings}).
\end{table}

\begin{figure}[!htbp]\SIfig
\centering
\includegraphics[width=\textwidth]{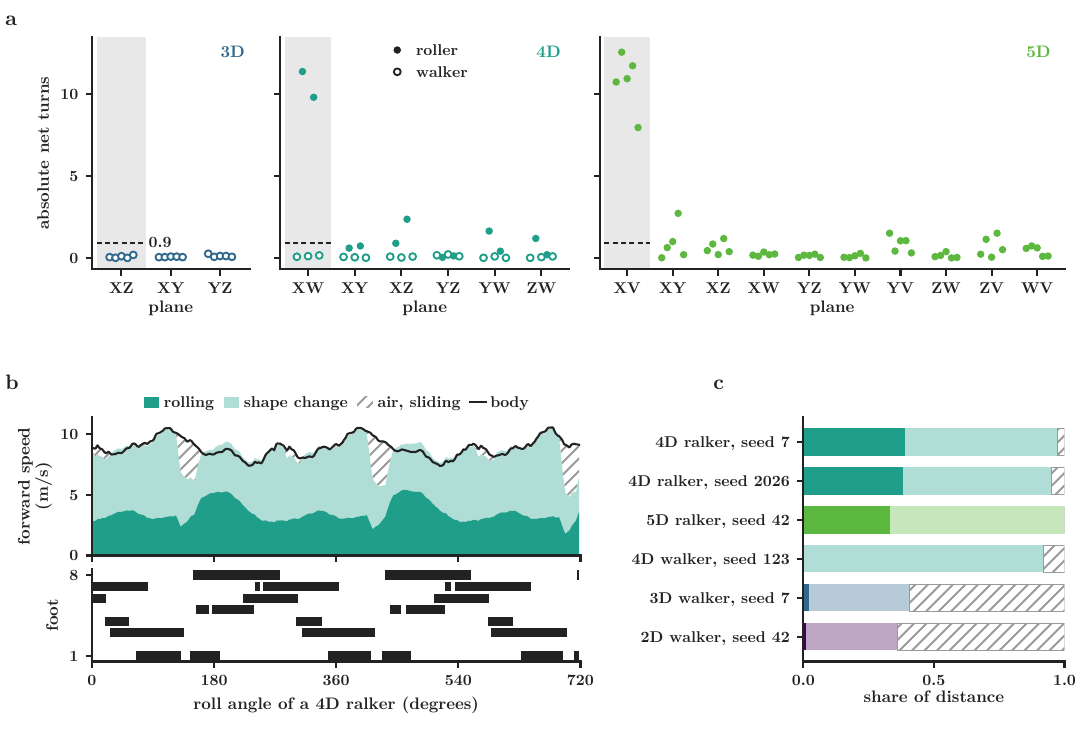}
\caption{\textbf{Rolling and \emph{ralking}.} \textbf{a}, Absolute net turns in 10\,s per coordinate plane, 3D--5D champions; shaded, plane of travel and gravity (XZ, XW and XV in 3D, 4D and 5D); dashed, rolling criterion. \textbf{b}, Forward speed of a 4D \emph{ralker} over two turns, split at ground contacts; below, ground contacts of eight body parts. \textbf{c}, The same split of the whole distance.}
\label{fig:ed-rolling}\label{fig:si-meas-roll}\label{fig:si-ralking}
\end{figure}

\paragraph{Rolling.} We measure rotation from the body as a whole, not from single nodes. At every recorded frame of a CPU replay we fit the rotation that best carries the starting shape, centred on the centre of mass and weighted by node mass, onto the current shape, and we add up the small rotations between frames in each coordinate plane. A champion rolls if it turns more than 0.9 times in 10\,s in the plane of travel and gravity. By this measure no 3D champion rolls, two of the five 4D champions roll and all five 5D champions do (Supplementary Fig.~\ref{fig:ed-rolling}a; Supplementary Table~\ref{tab:ed-champions}). Each roller turns in one plane close to the plane of travel and gravity, and less than half a turn in any plane at right angles to it. A cruder measure, the summed angle that each node sweeps about the centre of mass, counts 3D seed 123 as turning once, because its parts swing about the centre while the body as a whole barely turns.

\paragraph{\emph{Ralking}.}\phantomsection\label{sec:si-ralking} The 4D and 5D champions that roll also walk: they turn over 8 to 13 times in 10\,s while their bodies keep changing shape against the ground, which we call \emph{ralking}. Split at the ground contacts, about two fifths of their distance comes from rolling and three fifths from change of shape (Supplementary Fig.~\ref{fig:si-ralking}b, c); a rougher estimate, rolling without slip on a point below the centre of mass, credits rolling with about half. \emph{Ralkers} are almost never in the air (under 4\% of the time), unlike the 2D and 3D champions and every rolling-penalised champion, and in 4D their feet slip as much as the walkers' do, so rolling does not pay by sparing friction.

\paragraph{Rolling-penalised trials.} Rolling is a simple gait, and four- and five-dimensional champions found it on their own, so we asked whether evolution could also make walkers in those dimensions. We repeated the evolution with a penalty on rolling and changed nothing else, with three seeds (42, 7 and 123) in each dimension. The penalty is $6\,\Theta^2$, where $\Theta$ is the body's net rotation in revolutions in the plane of travel and gravity over the 10-s episode; it is subtracted from the distance travelled both in the objective the brain learns from and in the fitness that selects organisms. Swaying costs almost nothing under this penalty, a full turn costs 6\,m, and ten turns cost more than any organism travels. None of the 12 champions rolls (Supplementary Fig.~\ref{fig:ed-champions}; Supplementary Table~\ref{tab:ed-champions}), and their speeds are the dashed lines of Fig.~\ref{fig:goldilocks}. The three 5D walkers are slower than the 5D rollers and than the walkers of 2D to 4D. The trials show that the brain is large enough for a 5D body to walk, so the brain is not what limits the 5D organisms. A champion's brain is trained along its whole lineage, so champions are less exposed to the fixed budget than newborns: the three 5D walkers are 8 to 13 mutations from their newborns, 3,600 to 5,600 iterations of training.

\FloatBarrier
\subsubsection*{S14. Statistics}\phantomsection\label{sec:si-stats}\label{sec:S15}\pdfbookmark[2]{S14. Statistics}{bm:sec:si-stats}
\begin{table}[!htbp]\SItab
\centering\small
\caption{\textbf{Tests between dimensions, main runs.} Difference of means over the five main runs per dimension, with a 95\% interval and the exact two-sided permutation $p$ (smallest possible 0.008); Holm's adjustment over the six measures of each pair; $k=8$ generations. Tests that also use the rolling-penalised runs are in Supplementary Table~\ref{tab:si-stats-pooled}. Exploratory.}
\label{tab:si-stats}\label{tab:si-meas-stats}
\footnotesize
\begin{tabular}{@{}lrrrrr@{}}
\toprule
\textit{3D against 2D} & Mean 3D & Mean 2D & 3D $-$ 2D [95\% interval] & $p$ & Holm $p$ \\
Relative speed (body lengths\,s$^{-1}$) & 2.51 & 1.18 & +1.33 [+0.94, +1.74] & 0.008 & \textbf{0.048} \\
Froude number $\mathrm{Fr}_L$ & 2.17 & 1.03 & +1.14 [+0.82, +1.49] & 0.008 & \textbf{0.048} \\
Speed (m\,s$^{-1}$) & 8.49 & 8.54 & $-$0.06 [$-$0.47, +0.36] & 0.706 & 1.000 \\
Length (m) & 3.41 & 7.56 & $-$4.15 [$-$6.21, $-$2.27] & 0.008 & \textbf{0.048} \\
Distance (m) & 77.9 & 78.0 & $-$0.1 [$-$2.9, +2.9] & 0.952 & 1.000 \\
Mobile lineages, $k=8$ (\%) & 18.7 & 49.5 & $-$30.7 [$-$33.3, $-$28.0] & 0.008 & \textbf{0.048} \\
\midrule
\textit{4D against 2D} & Mean 4D & Mean 2D & 4D $-$ 2D [95\% interval] & $p$ & Holm $p$ \\
Relative speed (body lengths\,s$^{-1}$) & 2.94 & 1.18 & +1.76 [+1.22, +2.28] & 0.008 & \textbf{0.048} \\
Froude number $\mathrm{Fr}_L$ & 2.38 & 1.03 & +1.35 [+0.75, +1.99] & 0.008 & \textbf{0.048} \\
Speed (m\,s$^{-1}$) & 7.92 & 8.54 & $-$0.62 [$-$1.53, +0.37] & 0.143 & 0.286 \\
Length (m) & 2.75 & 7.56 & $-$4.82 [$-$6.85, $-$2.90] & 0.008 & \textbf{0.048} \\
Distance (m) & 72.3 & 78.0 & $-$5.7 [$-$12.9, +2.3] & 0.143 & 0.286 \\
Mobile lineages, $k=8$ (\%) & 4.2 & 49.5 & $-$45.3 [$-$47.6, $-$42.7] & 0.008 & \textbf{0.048} \\
\midrule
\textit{4D against 3D} & Mean 4D & Mean 3D & 4D $-$ 3D [95\% interval] & $p$ & Holm $p$ \\
Relative speed (body lengths\,s$^{-1}$) & 2.94 & 2.51 & +0.43 [$-$0.10, +0.95] & 0.087 & 0.349 \\
Froude number $\mathrm{Fr}_L$ & 2.38 & 2.17 & +0.21 [$-$0.41, +0.78] & 0.397 & 0.429 \\
Speed (m\,s$^{-1}$) & 7.92 & 8.49 & $-$0.56 [$-$1.47, +0.44] & 0.206 & 0.429 \\
Length (m) & 2.75 & 3.41 & $-$0.67 [$-$1.32, +0.03] & 0.056 & 0.278 \\
Distance (m) & 72.3 & 77.9 & $-$5.5 [$-$13.0, +2.8] & 0.143 & 0.429 \\
Mobile lineages, $k=8$ (\%) & 4.2 & 18.7 & $-$14.5 [$-$16.7, $-$12.3] & 0.008 & \textbf{0.048} \\
\midrule
\textit{5D against 4D} & Mean 5D & Mean 4D & 5D $-$ 4D [95\% interval] & $p$ & Holm $p$ \\
Relative speed (body lengths\,s$^{-1}$) & 2.73 & 2.94 & $-$0.20 [$-$0.96, +0.46] & 0.516 & 0.905 \\
Froude number $\mathrm{Fr}_L$ & 1.85 & 2.38 & $-$0.53 [$-$1.21, +0.17] & 0.111 & 0.413 \\
Speed (m\,s$^{-1}$) & 6.63 & 7.92 & $-$1.29 [$-$2.28, $-$0.32] & 0.016 & 0.095 \\
Length (m) & 2.50 & 2.75 & $-$0.24 [$-$0.99, +0.48] & 0.452 & 0.905 \\
Distance (m) & 58.4 & 72.3 & $-$13.9 [$-$22.9, $-$5.4] & 0.016 & 0.095 \\
Mobile lineages, $k=8$ (\%) & 2.9 & 4.2 & $-$1.3 [$-$3.0, +0.2] & 0.103 & 0.413 \\
\bottomrule
\end{tabular}
\end{table}

\begin{table}[!htbp]\SItab
\centering\small
\setlength{\tabcolsep}{4pt}
\caption{\textbf{Tests between dimensions, main and rolling-penalised runs.} Difference of means, higher minus lower dimension, in the five main runs, in the three rolling-penalised runs, and in all 16 runs of the two dimensions with a 95\% interval. $p$, exact two-sided permutation test over the 16 runs with dimension labels exchanged only within each condition (5,040 relabellings; smallest possible 0.0004). Holm's adjustment over the five measures (top) or the six pairs (bottom). Exploratory.}
\label{tab:si-stats-pooled}
\begin{tabular}{@{}lrrrrr@{}}
\toprule
\textit{4D against 3D} & Main & Penalised & All 16 [95\% interval] & $p$ & Holm $p$ \\
Relative speed (body lengths\,s$^{-1}$) & +0.43 & +0.42 & +0.43 [+0.09, +0.74] & 0.019 & 0.056 \\
Froude number $\mathrm{Fr}_L$ & +0.21 & +0.17 & +0.20 [$-$0.14, +0.53] & 0.224 & 0.224 \\
Speed (m\,s$^{-1}$) & $-$0.56 & $-$0.62 & $-$0.58 [$-$1.10, $-$0.07] & 0.027 & 0.056 \\
Length (m) & $-$0.67 & $-$0.70 & $-$0.68 [$-$1.07, $-$0.26] & 0.006 & \textbf{0.032} \\
Distance (m) & $-$5.5 & $-$6.3 & $-$5.8 [$-$10.1, $-$1.5] & 0.012 & \textbf{0.048} \\
\midrule
\textit{Relative speed} & Main & Penalised & All 16 [95\% interval] & $p$ & Holm $p$ \\
3D $-$ 2D & +1.33 & +1.23 & +1.29 [+1.05, +1.53] & 0.0004 & \textbf{0.002} \\
4D $-$ 2D & +1.76 & +1.65 & +1.72 [+1.38, +2.04] & 0.0004 & \textbf{0.002} \\
5D $-$ 2D & +1.55 & +0.77 & +1.26 [+0.78, +1.74] & 0.0004 & \textbf{0.002} \\
4D $-$ 3D & +0.43 & +0.42 & +0.43 [+0.09, +0.74] & 0.019 & 0.056 \\
5D $-$ 3D & +0.22 & $-$0.46 & $-$0.03 [$-$0.50, +0.43] & 0.878 & 0.878 \\
5D $-$ 4D & $-$0.20 & $-$0.88 & $-$0.46 [$-$0.97, +0.07] & 0.083 & 0.167 \\
\bottomrule
\end{tabular}
\end{table}

The run is the unit of replication: five seeds per dimension in the main runs and three in the rolling-penalised trials. Error bars are $t$-based 95\% confidence intervals of the mean over runs. On the main runs we compare 2D with 3D and 4D, 3D with 4D, and 4D with 5D on six measures of each run (Supplementary Table~\ref{tab:si-stats}): for each, the difference of means with a 95\% interval from inverting an exact two-sided permutation test over all 252 ways of splitting ten runs into two groups of five\cite{ernst2004permutation}, the $p$ value of that test, and Holm's adjustment over the six measures of the pair\cite{holm1979simple}. With five runs against five the smallest possible $p$ is 0.008, so only a complete separation of the two groups can pass the adjustment. The measures and pairs were chosen after the five-seed values had been seen, and the pairs are not corrected against each other, so every test is exploratory. No newborn of 1,980 was mobile in 5D; the 95\% upper bound on that share is 0.19\% (Wilson interval\cite{wilson1927probable}). The rolling 4D and 5D champions are included in every test.

The rolling-penalised runs are separate evolutions and give a second estimate of each difference. For 4D against 3D it agrees with the main runs: 4D champions are ahead by 0.43 body lengths per second in the main runs and by 0.42 in the penalised runs (Supplementary Table~\ref{tab:si-stats-pooled}). We therefore test all 16 runs of two dimensions together with an exact permutation test stratified by condition: dimension labels are exchanged only among the main runs and only among the penalised runs, and the statistic is the difference between the two dimensions' means over the 16 runs. The interval comes from inverting this test, as above. For relative speed, 4D against 3D, the test gives $p = 0.019$; this is the value quoted in the main text and in Fig.~\ref{fig:front}. The main runs alone give 0.087, and the three penalised runs alone 0.20, where the smallest possible $p$ is 0.1. 4D champions are also shorter and travel less far than 3D ones, which is why we compare dimensions by measures scaled to body size, and their Froude numbers do not differ clearly. A main run and a penalised run with the same seed draw the same random newborns; their brains, their selection and their lineages differ. For pairs that include 5D the two conditions disagree, because the penalised 5D walkers are much slower than the 5D rollers, so the pooled 5D differences mix two unlike groups.

\FloatBarrier
\subsubsection*{S15. Compute}\phantomsection\label{sec:si-compute}\label{sec:S16}\pdfbookmark[2]{S15. Compute}{bm:sec:si-compute}
Supplementary Table~\ref{tab:si-hardware} gives the hardware and time of the 20 reported runs; every run's settings are in the code repository (release \texttt{v1.0}). Fitness is not bit-reproducible on a GPU, because the order of atomic additions varies between runs and contact amplifies the differences, so we quote fitness and Froude numbers to two significant figures. Cost rises steeply with dimension: a six-dimensional probe took more than 21\,s per body for one training iteration, against 2.0 to 2.3\,s in 5D, so one 6D generation would take at least 110 GPU-hours.

\begin{table}[!htbp]\SItab
\centering\small
\setlength{\tabcolsep}{4pt}
\caption{\textbf{Compute.} The 20 reported runs. Hours, wall-clock from the run logs, including the training of the first population; GPU-hours, hours times GPUs in use, summed over the five runs of that dimension.}
\label{tab:si-hardware}\label{tab:si-meas-hw}
\begin{tabular}{@{}lp{4.4cm}rrrr@{}}
\toprule
Dim. & GPUs per run & \shortstack{Bodies\\per batch} & \shortstack{Hours\\per run} & \shortstack{Hours per\\generation} & GPU-hours \\
\midrule
2D & 1 $\times$ RTX 2080 Ti & 48 & 34--42 & 1.1--1.3 & 184 \\
3D & 1 $\times$ RTX 2080 Ti$^{a}$ & 24$^{a}$ & 45--97 & 1.5--3.0 & 414 \\
4D & 1 $\times$ RTX PRO 6000 Blackwell$^{b}$ & 48$^{b}$ & 118--136 & 3.2--4.5 & 969 \\
5D & 2 $\times$ H200 & 24 & 199--287 & 6.2--9.7 & 2,269 \\
\bottomrule
\end{tabular}
\par\smallskip\raggedright\footnotesize $^{a}$Seed 42: one RTX PRO 6000 Blackwell, batch 48. $^{b}$Seed 42: two H100s at batch 24 for generations 0--3, then four RTX 2080 Ti at batch 12; four out-of-memory failures left 48 of its organisms with unvalidated fitness, none in the champion's lineage. Restarting or pausing a run, or changing its GPU, alters results only through floating-point differences. The RTX 2080 Ti cards are on a local server, the others at Empire AI. Batch size changes which seeded draws give a new body its starting weights, not their distribution. Software: Python 3.13, Taichi 1.7.4, PyTorch 2.8.0, NumPy 2.3.3.
\end{table}

\paragraph{Limits.} We evolved organisms under two settings only, with and without the penalty on rolling, and did not vary the physical parameters of the simulator. Each dimension has five main runs and three rolling-penalised runs; we did not launch more because of their computational cost. For the same reason we did not run six dimensions, where one generation would take at least 110 GPU-hours (\hyperref[sec:si-compute]{S15}).

\FloatBarrier
\end{document}